\pdfoutput=1
\documentclass[10pt,twocolumn,letterpaper]{article}

\usepackage[pagenumbers]{rfkeypoint}

\usepackage[T1]{fontenc}
\usepackage{microtype}
\usepackage{amsthm}
\usepackage{bm}
\usepackage{placeins}

\usepackage{tikz}
\usetikzlibrary{arrows.meta,positioning,calc}
\usepackage{pgfplots}
\pgfplotsset{compat=1.18}

\usepackage{xspace}
\newcommand{\modelnametext}{RF-Keypoint}
\newcommand{\modelname}{\mbox{\modelnametext}\xspace}

\newcommand{\R}{\mathbb{R}}
\newcommand{\x}{\mathbf{x}}
\newcommand{\y}{\mathbf{y}}
\newcommand{\g}{\mathbf{g}}
\newcommand{\bmu}{\bm{\mu}}
\newcommand{\bdelta}{\bm{\delta}}
\newcommand{\bSigma}{\bm{\Sigma}}
\newcommand{\bLambda}{\bm{\Lambda}}
\newcommand{\Lm}{\mathbf{L}}
\newcommand{\N}{\mathcal{N}}
\DeclareMathOperator*{\argmax}{arg\,max}

\newcommand{\papertitle}{\modelnametext: Continuous Density for Efficient Pose Estimation}
\title{\papertitle}
\author{}
\date{}

\newcommand{\fitcolumn}[1]{\resizebox{\ifdim\width>\linewidth\linewidth\else\width\fi}{!}{#1}}
\newlength{\cmptablewidth}
\newcommand{\cmptablesetup}{\footnotesize\renewcommand{\arraystretch}{0.85}\setlength{\tabcolsep}{2pt}}
\newcommand{\cmptablewidewidth}{\dimexpr\cmptablewidth*\textwidth/\columnwidth\relax}

\usepackage{xurl}
\definecolor{rfkblue}{rgb}{0.21,0.49,0.74}
\usepackage{xr-hyper}
\usepackage[pagebackref,breaklinks,colorlinks,allcolors=rfkblue]{hyperref}

\let\SupplementFloatBarrier\FloatBarrier
\renewcommand{\FloatBarrier}{}
\newcommand{\StatementPageBreak}{}

\author{Isaac Robinson \qquad Sergii Bondariev \qquad Ji\v{r}\'{\i} Borovec\\
Roboflow}
\hypersetup{pdfencoding=auto, pdftitle={\thetitle}, pdfauthor={Isaac Robinson, Sergii Bondariev, Ji\v{r}\'{\i} Borovec}}

\begin{document}

\maketitle

\begin{abstract}

The most accurate keypoint estimators lean on choices tied to one domain:
pretraining on a corpus curated for humans, extra pose datasets,
anatomical priors built into the architecture, or hand-tuned heatmap bandwidths.
Each must be redone for a new set of keypoints.
We introduce \modelname, a top-down pose estimator that uses none of them.
\modelname is a pure ViT on a foundation backbone pretrained on general web images.
It accepts native-aspect-ratio crops and processes them in a dense batch with no distortion and minimal padding.
It predicts a continuous (possibly multimodal) Gaussian-mixture density over each keypoint's location
and reads out the pose with an efficient mode-seeking step.
With 40$\times$ fewer FLOPs, our largest model edges out Sapiens-2B on COCO (82.4 vs.\ 82.2 AP)
and surpasses it on COCO-WholeBody (75.9 vs.\ 74.5 AP), establishing new state-of-the-art results.
Despite our high accuracy, all our models run in real time on a T4 GPU,
and our smallest model reaches 61.0 AP on COCO-WholeBody in $\sim$1ms per crop.
Beyond humans, \modelname also sets a new state of the art of 84.1 AP on AP-10K.
All results use no pose data beyond each benchmark's own training set,
except that our COCO-WholeBody models are initialized from COCO.

\end{abstract}

\begin{figure}[t]
  \centering
  \includegraphics[width=0.72\linewidth]{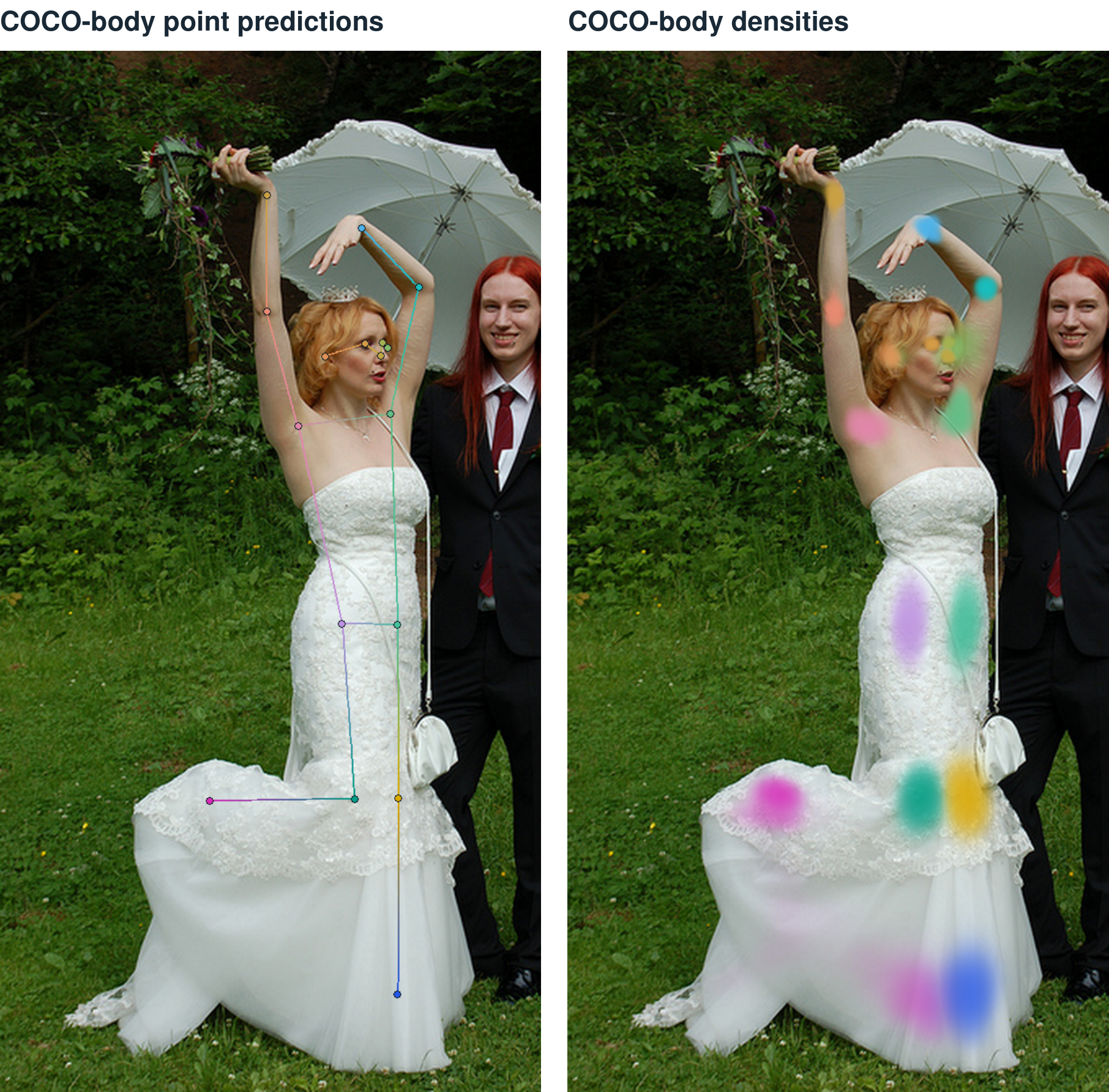}
  \caption{While the highest density occurs at the correct point, the model expresses uncertainty around the true location of the obscured ankle via a nontrivial density covering the bottom edge of the dress approximately one estimated leg length away from the more confident knee joint. The model believes the person is standing on one leg, but isn't certain.}
  \label{fig:qualitative-dress}
\end{figure}

\section{Introduction}
\label{sec:introduction}

Keypoint estimation, or pose estimation, is one of the fundamental tasks in computer vision, with applications from sports analytics to robotics.
A keypoint estimator aims to localize a predefined set of keypoints on an object, which together indicate its shape and configuration.
The problem is challenging due to occlusion, truncation, and variation in object appearance and viewpoint.
A useful estimator is fast, accurate, and easy to train for a new set of keypoints.

Recent gains in accuracy have largely come from tailoring methods to a domain.
Sapiens~\citep{khirodkar2024sapiens} pretrains on a corpus of over 300 million images curated to contain people.
DWPose~\citep{yang2023dwpose}, RTMW~\citep{jiang2024rtmw} and ViTPose++~\citep{xu2022vitposepp}
pool as many as fourteen pose datasets, the first two with distillation,
and CIGPose~\citep{li2026cigpose} reasons over the human skeleton with a graph neural network.
Even a generic heatmap method such as ViTPose~\citep{xu2022vitpose} must choose a bandwidth
for its Gaussian targets~\citep{luo2021rethinking}, and no single value suits every keypoint (\cref{sec:heatmap-target-bandwidth}).

These choices serve the domains they were made for, but they are hard to carry to a new one:
a curated corpus at that scale rarely exists for a new keypoint set,
a skeleton graph fits one topology,
and a bandwidth tuned for one set of keypoints may not suit another.
This invites a question: \textit{how can we design a pose estimator with minimal domain-specific structure
while maintaining high accuracy and low latency?}

To address this question, we introduce \modelname, a top-down pose estimator~\citep{xiao2018simple}
that uses none of these.
It predicts each detected object's keypoints from the crop around its bounding box.
In place of domain-specific pretraining, it starts from a vision foundation model pretrained on general web
images~\citep{simeoni2025dinov3,bolya2025perceptionencoderbestvisual}.
Its architecture is a pure ViT~\citep{dosovitskiy2021imageworth16x16words} with linear heads,
which encodes no anatomical prior and runs at low latency once compiled.
And rather than regressing heatmaps, it predicts a Gaussian mixture~\citep{bishop1994mixture} over each keypoint's location,
trained by maximum likelihood, so there is no target bandwidth to choose.

We introduce mixed-aspect-ratio batching for top-down pose estimation.
Rather than resizing every crop to one input shape~\citep{xiao2018simple,xu2022vitpose},
we resize each to the patch grid that best matches its box at a fixed token budget.
Nothing is distorted, and a box has to be extended far less to fill its input:
on COCO, the extension takes up 13\% of a crop on average, against 34\% for a fixed $256\times192$ crop.
And because every crop has exactly the same number of tokens, crops of different shapes share one dense batch in training,
and can do so at inference, with neither the sequence packing and attention masks of NaViT~\citep{dehghani2023navit}
nor the padding tokens of NaFlex~\citep{tschannen2025siglip2}.

The mixture is continuous like a regressed coordinate~\citep{li2021rle,mao2022poseur} and multimodal like a heatmap.
Because it is never rasterized, \modelname localizes directly from the backbone's stride-16 tokens, with no upsampling head.
And because it can keep several plausible locations, it can represent the ambiguity that occlusion creates.
In \cref{fig:qualitative-dress}, a dress hides the subject's leg, and the model spreads probability along the hem,
where the ankle could plausibly be, while still favoring the most likely reading, that she is standing on one leg.

Mean shift~\citep{fukunaga1975meanshift,carreira2000mode} seeks a mode of the mixture from its parameters;
smoothing the mixture first with the Gaussian kernel of object keypoint similarity (OKS)~\citep{ronchi2017benchmarking}
makes the smoothed density proportional to expected similarity to the true location
(ProbPose~\citep{purkrabek2025probpose} applies this criterion, with OKS's own constants, to discrete probability maps).
With OKS's own per-keypoint constants setting the kernel's width, its global maximum is the point of highest expected OKS;
we estimate the width from the model's own training errors instead, so no constants need to be supplied.
The same smoothed density scores each pose (\cref{sec:readout}).

\modelname uses no pose data beyond each benchmark's own training set,
apart from initializing our COCO-WholeBody models from COCO.
On the same person detections as Sapiens-2B~\citep{khirodkar2024sapiens,sapiensposemodels} and with flip testing for both,
our largest model at 576 tokens edges it out on COCO~\citep{lin2014coco} (82.4 vs.\ 82.2 AP)
and surpasses it on COCO-WholeBody~\citep{jin2020wholebody} (75.9 vs.\ 74.5 AP) with 40$\times$ fewer FLOPs per crop.
All of our models run in real time on a T4 GPU, at 0.9 to 14\,ms per crop in a single pass,
and the smallest reaches 61.0 AP on COCO-WholeBody in 1.1\,ms.
The same recipe carries over beyond humans, starting from the foundation backbone alone:
\modelname sets a new state of the art of 84.1 AP on AP-10K~\citep{yu2021ap10k}.

Following RF-DETR~\citep{rfdetr}, we measure accuracy on the same compiled engine that we time.
We also evaluate \modelname the way top-down estimators are usually deployed, as the second stage behind an object detector,
alongside one-stage methods such as YOLO26~\citep{jocher2026yolo26} and RTMO~\citep{lu2024rtmo}.
A two-stage system runs with a confidence threshold in practice,
so we measure the accuracy and latency of every system at the threshold that maximizes its F1@mOKS,
the F1 score averaged over OKS thresholds (\cref{sec:f1_moks}).
At that operating point on COCO, \modelname-S behind RF-DETR Nano reaches a higher F1@mOKS than every one-stage method we measured.
It runs 3.1$\times$ faster than the most accurate of them, ECPose-X~\citep{liu2026edgecrafter}.
The next most accurate, RTMO-L, is trained on seven human pose datasets and is still 1.9$\times$ slower than \modelname-S.

In summary, our contributions are:
\begin{itemize}
    \item \modelname, a transferable pose estimator that pairs foundation-model pretraining with maximum-likelihood training
          of a per-keypoint Gaussian mixture
    \item mixed-aspect-ratio batching for top-down pose estimation
    \item readouts and a pose score computed from the mixture's parameters, without rasterization
    \item a kernel width estimated from the model's own training errors,
          which leaves no per-keypoint bandwidth to set by hand in training or at inference
        \item an operating-point protocol for comparing one- and two-stage pose estimators,
          which measures their latency at the confidence threshold that maximizes F1@mOKS
        \item a model family that lies along the accuracy--latency Pareto frontier over two orders of magnitude of FLOPs
          on COCO, COCO-WholeBody, and AP-10K,
          setting a new state of the art on all three benchmarks
\end{itemize}

\section{Related Work}
\label{sec:related}

\subsection{Keypoint representations}

Heatmap estimators~\citep{xiao2018simple,sun2019hrnet,xu2022vitpose} fit a dense map to Gaussians of hand-set bandwidth,
which scale-adaptive regression~\citep{luo2021rethinking} learns to adjust.
A coordinate is read from the map's refined peak, as in DARK~\citep{zhang2020dark}, or, in integral regression~\citep{sun2018integral}, from its expectation,
which can fall between modes.
Other maps are trained as distributions: a softmax over positions in Mask R-CNN~\citep{he2017maskrcnn},
and separate bins for $x$ and $y$ in SimCC~\citep{li2022simcc} and RTMPose~\citep{jiang2023rtmpose},
which cannot say which $x$ peak belongs with which $y$ peak when a keypoint has two candidate locations;
RTMO~\citep{lu2024rtmo} trains such bins by maximum likelihood with a learned variance.

Closer to our representation are voting methods.
In G-RMI~\citep{papandreou2017towards}, a top-down estimator, and in PersonLab~\citep{papandreou2018personlab},
every position near a keypoint votes for it with an offset and the votes are accumulated;
A2J~\citep{xiong2019a2j} averages such votes with softmax weights, as the mean of our mixture does;
and PifPaf~\citep{kreiss2019pifpaf} gives each vote a learned spread and scale and decodes a sum of confidence-weighted Gaussians at the voted positions.
Mixture density networks~\citep{bishop1994mixture} train such a sum by maximum likelihood, and one-stage estimators use them for whole poses:
on the offsets from a person's center in Mixture Dense Regression~\citep{varamesh2020mixture},
and with one Laplace component per feature-pyramid cell standing for one person in MDPose~\citep{seo2023mdpose}.
\modelname trains G-RMI's per-crop, per-keypoint votes as a mixture density network:
each token's vote is a full-covariance Gaussian, and the likelihood replaces the voting radius, the offset loss and the accumulated map.

LUVLi~\citep{kumar2020luvli} predicts a full covariance for each facial landmark through its Cholesky factor, as we do for the inverse covariance,
and RLE~\citep{li2021rle} and Poseur~\citep{mao2022poseur} learn the shape of the error distribution
with a normalizing flow~\citep{dinh2017realnvp} needed only in training.
These methods output one location and one spread per keypoint; a mixture can also put weight on several separate locations.

\subsection{Readout and confidence}

ProbPose~\citep{purkrabek2025probpose} predicts a normalized discrete probability map for each keypoint and a separate presence probability,
and reads out the pixel of highest expected OKS, found by convolving the map with the OKS kernel.
\modelname's readout maximizes an expected similarity of the same form over a continuous mixture:
convolving a Gaussian mixture with a Gaussian kernel gives another Gaussian mixture,
and mean shift~\citep{fukunaga1975meanshift,carreira2000mode} seeks its maximum from the parameters.
ProbPose also trains its map against the kernel; \modelname trains by likelihood, and the kernel enters only at readout.
For confidence, RLE uses the predicted spread,
and Poseur estimates the probability within a hand-set distance of the prediction by approximating the density with a Laplace distribution~\citep{mao2022poseur}.
PersonLab~\citep{papandreou2018personlab} weights each keypoint's expected OKS under its accumulated votes by its presence,
and \citet{gu2024calibration} derive the expected OKS under a Gaussian in closed form and train a branch, CCNet, to regress each keypoint's OKS,
weighting keypoints by predicted visibility.
Our pose score has this structure, in closed form from the mixture (\cref{sec:readout}).
ProbPose, PersonLab and CCNet take the kernel's width from the benchmark's per-keypoint OKS constants,
ProbPose in training and at readout, PersonLab in its score, and CCNet in its training target;
elsewhere such widths are tuned on held-out data, as the per-part mean-shift bandwidths of \citet{shotton2011realtime} are.
\modelname estimates the width from the model's own training errors, which removes it as a hyperparameter:
with likelihood training, no per-keypoint bandwidth is set by hand, in training or at inference.

\subsection{Backbones, generality and batching}

ViTPose~\citep{xu2022vitpose} showed that a plain vision transformer~\citep{dosovitskiy2021imageworth16x16words},
pretrained by masked image modeling~\citep{he2022mae} and topped with a light decoder, is a strong pose estimator.
Later work adds pose-specific data and structure.
ViTPose++~\citep{xu2022vitposepp} and PoseBH~\citep{jeong2025posebh} train one backbone jointly on human, animal and whole-body datasets,
and estimators for whole-body pose~\citep{jin2020wholebody} add distillation (DWPose~\citep{yang2023dwpose}, RTMW~\citep{jiang2024rtmw})
or a skeleton graph (CIGPose~\citep{li2026cigpose}).
Sapiens~\citep{khirodkar2024sapiens} and Sapiens2~\citep{khirodkar2026sapiens2} pretrain on 300 million and one billion human images.
X-Pose~\citep{yang2024xpose} and category-agnostic estimators~\citep{xu2022pomnet} aim at generality from the other side:
they take the keypoint set as a prompt, so that one model serves many sets.
\modelname keeps ViTPose's plain ViT and trains on one benchmark at a time, with our COCO-WholeBody models starting from our COCO models;
what changes is its initialization, a general-purpose foundation model
(DINOv3~\citep{simeoni2025dinov3}, or Perception Encoder~\citep{bolya2025perceptionencoderbestvisual} at the smallest size),
its input and its output.

Aspect-ratio bucketing, as in SDXL~\citep{podell2024sdxl}, fills each batch from one bucket of a single shape,
and Pix2Struct~\citep{lee2023pix2struct,pix2structrelease}, NaViT~\citep{dehghani2023navit} and NaFlex~\citep{tschannen2025siglip2}
mix shapes in a batch with padding tokens or packed sequences, and attention masks.
A crop, unlike an image, can be extended to fill any patch grid, so \modelname chooses among grids with the same number of tokens:
crops of different aspect ratios form one dense batch in training, with neither padding tokens nor packed sequences,
and the same property lets a frame's crops run as one dense batch at inference (\cref{sec:architecture}).

\subsection{One-stage systems and evaluation}

RTMO~\citep{lu2024rtmo} and YOLO26~\citep{jocher2026yolo26} predict all poses in one pass with a YOLO-style head,
and DETRPose~\citep{janampa2025detrpose} and ECPose~\citep{liu2026edgecrafter} with a set-prediction decoder.
Their cost is largely independent of the number of people, while a top-down system's grows with the boxes it keeps,
so a latency comparison depends on how crowded the images are and on the confidence threshold.
Rex-Omni~\citep{jiang2025rexomni} reports keypoint F1 averaged over OKS thresholds,
and in its box-detection experiments it takes the highest F1 over a confidence sweep for detectors that output scores.
LRP~\citep{oksuz2018lrp,oksuz2022lrp} likewise evaluates a detector at its optimal threshold.
Our protocol also evaluates each system at its best threshold, with COCO matching and with latency measured there (\cref{sec:exp-f1}).
\section{Methods}
\label{sec:methods}

\subsection{Model architecture}
\label{sec:architecture}

\begin{figure*}[t]
  \centering
  \includegraphics[width=\textwidth]{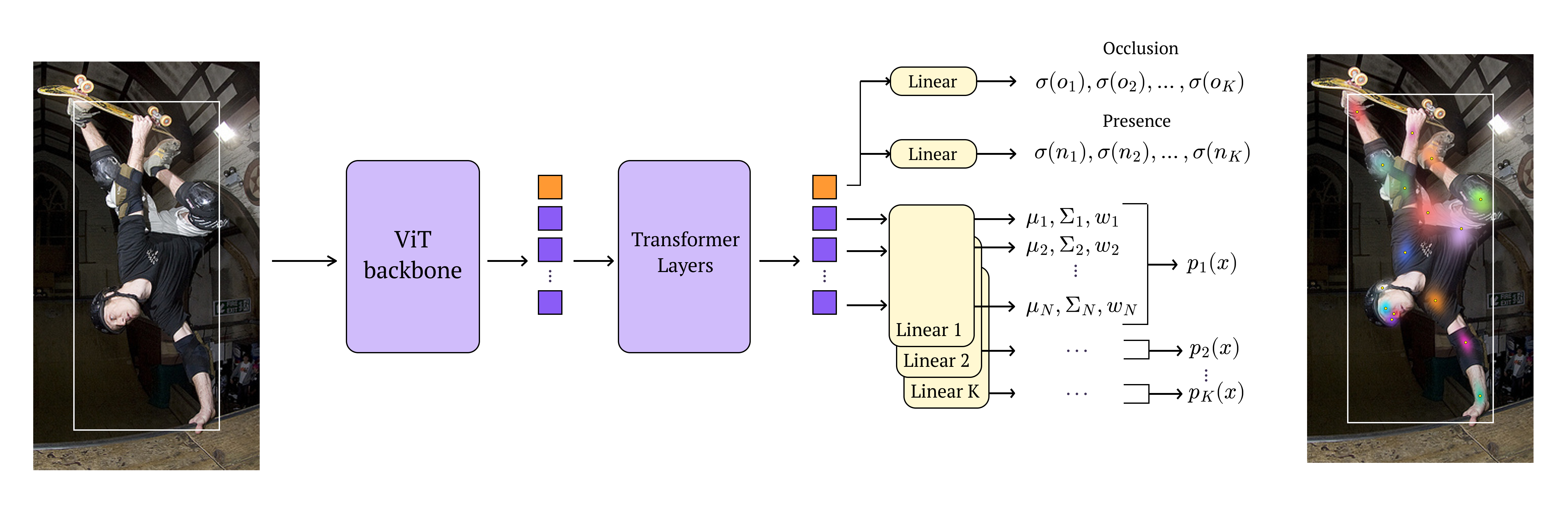}
  \caption{\modelname architecture. A detected box is cropped to the patch grid that best matches its aspect ratio
  and encoded by a ViT backbone and extra transformer layers. Linear heads on the CLS token (orange) predict per-keypoint occlusion and
  presence. For each keypoint $k$, a linear layer applied to every patch token (purple) predicts one Gaussian component,
  $(\mu_m, \Sigma_m)$, and a logit. A softmax over all tokens turns the logits into the weights $w_m$. The $N$ components form the mixture $p_k(x)$, which carries the model's
  prediction as to the distribution of the keypoint's possible locations (right).}
  \label{fig:architecture}
\end{figure*}

For each box from an object detector, \modelname maps a crop to one probability density per keypoint:
its estimate of where that keypoint is, and of how uncertain that is (\cref{fig:architecture}).
A readout then computes coordinates and a pose score from the densities.

\paragraph{Backbone and extra transformer layers.}
We base our architecture on ViTPose~\citep{xu2022vitpose} because it is simple and uses a pretrained ViT backbone~\citep{dosovitskiy2021imageworth16x16words}.
The backbone for \modelname is a plain ViT with patch size $16$, initialized from a vision foundation model:
DINOv3~\citep{simeoni2025dinov3} ViT-S, ViT-B and ViT-L for \modelname-S, -M and -L,
and Perception Encoder (PE)~\citep{bolya2025perceptionencoderbestvisual} for \modelname-N, because there is no ViT-Ti size for DINOv3.
Both encode position with rotary embeddings (RoPE)~\citep{su2021roformer} computed from each crop's own grid,
so the pretrained weights accept every grid above.
\modelname-M and \modelname-L append two freshly initialized extra transformer layers after the backbone,
which buys the larger models accuracy at some cost in latency (details in \cref{app:architecture}).

\paragraph{Mixed-aspect-ratio batching.}
Top-down estimators conventionally resize every crop to one input shape, such as $256\times192$~\citep{xiao2018simple,xu2022vitpose}:
a box of any other aspect ratio is extended until it fits, and part of the input is spent outside the object.
We fix the number of tokens instead of the shape.
A crop, unlike a whole image, has no fixed extent, so we are free to make it fit a patch grid exactly.
Given a token budget $N$, we enlarge the box by $1.25\times$ for context,
pick the grid closest to the box in aspect ratio,
and extend the box to that ratio before resampling.
The object is not distorted, and because boxes vary widely in shape, the extension is far smaller than with a single shape:
over the person boxes of COCO val2017, a fixed $256\times192$ crop spends on average 34\% of its area outside the enlarged box,
and the per-crop grid 13\% at $N=240$.
At $N=240$ the grids are $16\times15$, $20\times12$ and $24\times10$ patches and their transposes (\cref{tab:grids} lists every budget).
Every crop in a batch then has exactly $N$ tokens, so crops of different shapes form one dense batch in training, with no padding tokens or attention masks, and can be batched the same way at inference.
Training samples the budget for each batch (\cref{sec:exp-implementation}), so one set of weights runs at several budgets;
inference uses $N=240$ unless stated otherwise.
\Cref{tab:ablation-ladder} isolates the effect of the per-crop grid and of training across budgets.

\paragraph{Prediction heads.}
The prediction heads are linear.
One projection maps every patch token to $6K$ numbers, the parameters of one Gaussian component for each of the $K$ keypoints (\cref{sec:gmm}),
so the density is predicted directly on the stride-16 token grid, with no upsampling stage.
Two more, on the CLS token, give a presence logit and an occlusion logit per keypoint:
presence weights the pose score (\cref{sec:readout}), and occlusion is reported for downstream use.

\subsection{Gaussian mixture model}
\label{sec:gmm}
For each keypoint, \modelname predicts the density of its location in the crop as a Gaussian mixture~\citep{bishop1994mixture}
with one component per patch token,
\begin{equation}
  p(\x) = \sum_{m=1}^{N} w_m\, \N\!\left(\x;\, \bmu_m,\, \bSigma_m\right),
  \label{eq:p_gmm}
 \end{equation}
where we omit the keypoint index.
Token $m$ predicts its component's mean as an offset from its own grid position, $\bmu_m = \g_m + \bdelta_m$;
its precision matrix $\bSigma_m^{-1}$ through the three entries of a Cholesky factor, which keeps it positive definite by construction
and its log-density cheap to evaluate (\cref{app:component});
and a logit, with the weights $w_m$ a softmax of the logits over all tokens.
Each token thus votes for a location near itself, at sub-cell resolution,
and its covariance says how far and in which direction the vote may be off.
The mixture is continuous, so its resolution is not bound to the token grid.
Where the image leaves a location ambiguous, it can stay diffuse or keep several separated modes instead of collapsing to one point.
Each keypoint has its own mixture: the densities are per-keypoint marginals, not a joint density over the pose.

We train by maximum likelihood.
Let $\y_k$ be the annotated location of keypoint $k$,
and let $v_k \in \{0, 1\}$ indicate that it is annotated within the crop, whether visible or occluded.
The loss for one instance is
\begin{equation}
  \mathcal{L} = \frac{1}{K} \sum_{k=1}^{K}
  \Bigl[
    -v_k \log p_k(\y_k) + \ell^{\mathrm{presence}}_k
    + \ell^{\mathrm{occlusion}}_k
  \Bigr],
  \label{eq:loss}
\end{equation}
where $\ell^{\mathrm{presence}}_k$ is a binary cross-entropy that trains the presence probability $\lambda_k$ toward $v_k$,
and $\ell^{\mathrm{occlusion}}_k$ is a binary cross-entropy on the occlusion label of annotated keypoints (\cref{sec:a_gmm}).
There is no target heatmap and no auxiliary coordinate loss, and hence no target bandwidth to choose:
the weights, offsets and covariances are shaped by the likelihood alone,
so how far a density spreads, and into how many modes, is itself learned.
Presence is predicted apart from the mixture weights,
so the mixture remains the density of the location given that the keypoint is present.

\subsection{Density-based readout and scoring}
\label{sec:readout}
The mixture is the model's uncertainty about where a keypoint is (\cref{fig:qualitative-dress,fig:qualitative-rooftop-knee}),
and we read one location per keypoint and one score per pose directly from its parameters, without rasterizing it.

\paragraph{Keypoint location.}
The mean of the mixture is the simplest point estimate, but under a multimodal density it can fall between modes,
where the density can be nearly zero (\cref{fig:mean-vs-mode}).
The mode commits to one hypothesis instead.
It has no closed form, but mean shift~\citep{fukunaga1975meanshift}, in its form for Gaussian mixtures~\citep{carreira2000mode},
seeks modes from the mixture's parameters:
we run three fixed-point steps from the means of the eight components with the highest weighted peaks
and keep the end point of highest density.
The mode, however, sees only the height of the density:
a narrow spike can be the highest peak while carrying little local probability mass (\cref{fig:smooth}).
What matters is how well a prediction is expected to score.
Object keypoint similarity (OKS)~\citep{ronchi2017benchmarking} scores a prediction $\x$ against a true location $\y$
with a Gaussian kernel, $\phi_\beta(\x, \y) = \exp(-\lVert \y - \x \rVert^2 / 2\beta^2)$,
and our readout is the prediction with the highest expected similarity under the predicted density:
\begin{equation}
\begin{aligned}
  \hat{\x}_{\mathrm{smooth}}
  &= \argmax_{\x}\, \mathbb{E}_{\y \sim p}\bigl[\phi_\beta(\x, \y)\bigr]
  = \argmax_{\x}\, p_\beta(\x), \\
  p_\beta(\x) &= \sum_{m=1}^{N} w_m\, \N\!\left(\x;\, \bmu_m,\, \bSigma_m + \beta^2 \mathbf{I}\right).
\end{aligned}
  \label{eq:smoothed-mode-def}
\end{equation}
Here $p_\beta$ is the density smoothed by the kernel.
ProbPose~\citep{purkrabek2025probpose} applies this criterion, with OKS's own constants, to discrete probability maps, by convolving them with the kernel.
Smoothing a Gaussian mixture with a Gaussian only widens its components, so $p_\beta$ is again a mixture with the same weights and means,
and the same mean-shift search, run on its components, finds its mode (derivation in \cref{sec:a_readout}).
Lengths in \cref{eq:smoothed-mode-def} are in units of the square root of the crop area, in which the kernel is isotropic;
\cref{app:kappa} gives the widening in grid units.
The smoothed mode reduces to the mode of $p$ as $\beta \to 0$ and approaches the mean as $\beta \to \infty$;
the kernel width selects the point in between.

\paragraph{Kernel width.}
The width $\beta$ is a tolerance, the distance within which a prediction still counts as close,
and is separate from the uncertainty that $p$ expresses.
OKS sets it for each keypoint and object as the product of the object's scale and a per-keypoint constant
derived from the spread of human annotations~\citep{ronchi2017benchmarking},
and such constants exist only for the keypoint sets they were measured on.
We keep the form, $\beta_k = \kappa_k s$, where $s$ is the square root of the box area relative to the crop,
but estimate $\kappa_k$ from the model itself:
during training we track the scale-normalized error of the unsmoothed mode on each keypoint
and set $\kappa_k$ to its per-axis root mean square over each epoch.
These values are fixed at inference (\cref{app:kappa}).
With OKS's own constants and scale, the readout would maximize each keypoint's expected OKS exactly.
Ours stand in for them: the kernel has the same form, with its width set by the model's own training error,
so a new keypoint set needs no annotator-derived constants.
Together with likelihood training, this leaves \modelname with no per-keypoint bandwidth to set by hand.

\paragraph{Pose score.}
AP ranks poses by a confidence score, and the ideal score is the OKS a pose will achieve.
We use the same smoothed density as a proxy for it.
With $\hat{\x}_k$ the smoothed mode of keypoint $k$, the expected similarity there,
$E_k = \mathbb{E}_{\y \sim p_k}[\phi_{\beta_k}(\hat{\x}_k, \y)] = 2\pi\beta_k^2\, p_{k,\beta}(\hat{\x}_k) \in (0, 1]$,
is the value the readout has just maximized,
and it approaches $1$ only when the mixture concentrates at $\hat{\x}_k$.
For a single isotropic Gaussian, $E_k$ reduces to the expected OKS that \citet{gu2024calibration} derive.
PersonLab~\citep{papandreou2018personlab} scores a keypoint by its presence probability times its expected OKS under a Hough score map,
and averages over all keypoints;
CCNet~\citep{gu2024calibration} instead divides by the total predicted visibility, following the form of OKS.
Our score has this structure, with $E_k$ in closed form and the presence probability $\lambda_k$ as the weight,
so that keypoints the model believes absent neither raise nor lower it,
just as unannotated keypoints do not enter OKS.
The reported confidence multiplies it by the detector's confidence $b$ in the box:
\begin{equation}
  \mathrm{score} = \frac{\sum_{k} \lambda_k\, E_k}{\sum_k \lambda_k},
  \qquad
  \mathrm{confidence} = b \cdot \mathrm{score}.
  \label{eq:score-def}
\end{equation}
\Cref{tab:gmm-readouts} separates the effect of the readout from that of the score, and \cref{sec:a_scoring} gives the details.
\section{Experiments}
\label{sec:experiments}

\subsection{Implementation details}
\label{sec:exp-implementation}

\paragraph{Datasets and boxes.}
We evaluate on three keypoint sets.
COCO~\cite{lin2014coco} has 17 body keypoints and COCO-WholeBody has 133, covering the body, feet, face and hands~\cite{jin2020wholebody},
and for both we train on train2017 and report on val2017.
AP-10K~\cite{yu2021ap10k} has 17 keypoints on mammals of 54 species.
On COCO, comparisons with other top-down models use shared person boxes:
\emph{det56}, the detections released with Simple Baselines~\cite{xiao2018simple} (56.4 person AP),
or \emph{det70}, those released with the Sapiens code~\cite{sapiensposemodels}.
In the comparison with one-stage methods, the boxes come from RF-DETR~\cite{rfdetr} (\cref{sec:exp-f1}).

\paragraph{Training.}
We train with AdamW~\cite{loshchilov2019decoupled} at a constant learning rate of $10^{-3}$ after a 500-step warmup,
and evaluate a power-function exponential moving average (EMA) of the weights~\cite{karras2024edm2} with a relative standard deviation of $0.05$.
We train to convergence, within 200 epochs, and report the epoch with the highest validation AP.
The batch size is 512, the weight decay $0.1$ and the layer-wise learning-rate decay $0.8$,
with drop-path rates~\cite{huang2016stochasticdepth} of $0.0$, $0.1$, $0.2$ and $0.4$ for \modelname-N, -S, -M and -L.
Augmentation is geometric and follows ViTPose~\cite{xu2022vitpose}, with random flips, scaling, rotation and half-body crops,
to which we add a jitter of the crop center.
Each batch draws its token budget $N$ from $\{144, 240, 400, 576\}$,
and a quarter of the crops get the most nearly square grid instead of the best fit (\cref{sec:architecture}).
Our COCO-WholeBody models start from our COCO models, and our other models from the foundation backbone alone.

\paragraph{Evaluating uncertainty.}
For \cref{fig:qualitative-dress} and the further examples in \cref{sec:qualitative-appendix},
we rasterize the predicted densities, with one color per keypoint or anatomical group.
The extent of a density shows how uncertain a location is, and separated peaks show competing hypotheses.
We check whether the model's probability regions contain the keypoint as often as they should (\cref{sec:uncertainty-calibration}).
Averaged over annotated keypoints they do: the 50\% regions contain the annotation 50.2\% of the time, and the 95\% regions 94.5\%.

\paragraph{Latency and accuracy.}
Following RF-DETR~\cite{rfdetr}, the accuracy--latency tables (\cref{tab:exp-coco,tab:exp-wholebody,tab:exp-f1}) measure both on the same artifact.
For each baseline we take the authors' released checkpoint.
Every model that we time, ours included, is exported to ONNX, compiled with TensorRT~10.4 (CUDA~12.8) in FP16,
keeping layers in FP32 where a model needs it for numerical stability, and timed{} on an NVIDIA T4.
We make a reasonable effort to optimize each baseline's implementation for TensorRT.
Pose-stage latency is measured per crop{} at batch size 1. It covers the network, keypoint decoding and the pose score,
and excludes the detector and the pre- and post-processing that all top-down models share.
For end-to-end latency we time one full image at a time, starting from the resized image on the GPU.
For our two-stage systems this covers the detector, confidence filtering, cropping and a single pose pass over all retained crops.
For a one-stage model it covers the network and its post-processing, including NMS for RTMO~\cite{lu2024rtmo}.
The accuracy--latency comparisons use no flip testing, which doubles the cost of the pose stage and is typically not Pareto-optimal.
The tables also list AP with flip testing, for comparison with published numbers,
and \cref{sec:metric-mismatches} explains where our measurements significantly differ from published ones.
In the tables, Resolution is height $\times$ width in pixels. For \modelname it is the token budget (``tok.'') instead,
because the input shape follows the crop (\cref{tab:grids}).
Measured latency matters because FLOPs do not predict it.
CIGPose~\cite{li2026cigpose}, for example, adds little to the FLOPs of the RTMPose models it builds on but adds disproportionately more latency.

Since we compare accuracy against measured latency, we include only methods with released code and checkpoints, which we can time ourselves.
We will release the code and checkpoints of \modelname.

\subsection{Ablation and analysis}
\label{sec:exp-ablation}

Starting from the released ViTPose-S~\cite{xu2022vitpose,vitposerelease} and ending at \modelname-S, we ablate the components of \modelname one at a time:
the training recipe, the foundation backbone, the training objective, the readout, the head,
and finally mixed-aspect-ratio batching and training across token budgets.

\label{sec:ablations}

\Cref{tab:ablation-ladder} applies the changes cumulatively.
The simplified recipe (row 2) is that of \cref{sec:exp-implementation}: a constant learning rate of $10^{-3}$, EMA,
one layer-wise decay for all model sizes, and no padding in the patch-embedding convolution.
A constant learning rate needs no handcrafted schedule, so the recipe can move to a dataset whose convergence rate is unknown,
and the recipe as a whole costs no accuracy ($+0.2$ AP).
Replacing the MAE backbone with DINOv3 (row 3) adds 1.2 AP and, through its CLS and register tokens, 0.3\,ms.
Replacing the heatmap objective with the mixture, read out at its mean (EV, row 4), loses 1.5 AP by itself.
The smoothed mode and the density score (row 5) then gain 3.1 (separated in \cref{tab:gmm-readouts}),
but on the dense output of a deconvolutional head the readout nearly doubles the latency.
Supervising occlusion (row 6) changes neither accuracy nor latency appreciably, and gives a prediction that downstream applications can use.
A direct-token head (row 7), which predicts the mixture from the patch tokens, halves the latency for 0.1 AP,
because the readout then runs on the token grid instead of the upsampled map.
Raising the input resolution to 240 tokens (row 8) adds 1.1 AP and returns to the latency of the heatmap model (row 3).
Mixed-aspect-ratio batching (row 9) adds another 0.5 AP. Each crop gets the patch grid closest to its box,
so the box is extended less and more of the input covers the object.
Training across token budgets (row 10) leaves accuracy unchanged and lets one set of weights run at several budgets,
a tradeoff between accuracy and latency that can be made at inference time.

\begin{table}[!tb]
  \centering
  \small
  \caption{Small-model ablation ladder on COCO val2017 using ground-truth
  boxes and no flip testing. Changes are cumulative and $\Delta$ is the AP
  difference from the preceding row. Latency is per crop on T4.
  Each row uses its score-optimizing checkpoint.}
  \label{tab:ablation-ladder}
  \begin{tabular}{@{}rlrrr@{}}
    \toprule
    \# & Configuration & AP & $\Delta$ & \shortstack{Latency\\(ms)} \\
    \midrule
    1 & ViTPose-S reference & 75.2 & --- & 1.1 \\
    2 & Simplified training recipe & 75.4 & $+0.2$ & 1.1 \\
    3 & DINOv3-S backbone & 76.6 & $+1.2$ & 1.4 \\
    4 & GMM objective + EV readout & 75.1 & $-1.5$ & 1.4 \\
    5 & Smoothed mode readout & 78.2 & $+3.1$ & 2.6 \\
    6 & Occlusion supervision & 78.1 & $-0.1$ & 2.6 \\
    7 & Direct-token head & 78.0 & $-0.1$ & 1.3 \\
    8 & Fixed input, 240 tokens & 79.1 & $+1.1$ & 1.4 \\
    9 & Mixed-aspect-ratio batching & \textbf{79.6} & $+0.5$ & 1.4 \\
    10 & Training across token budgets & 79.6 & $-0.0$ & 1.4 \\
    \bottomrule
  \end{tabular}
\end{table}

\paragraph{Readout.}
\Cref{tab:gmm-readouts} separates localization from pose scoring on one fixed \modelname-S checkpoint.
Reading out the mode instead of the mean adds 1.0 AP.
Scoring a pose by its presence-weighted expected similarity (\cref{eq:score-def}, ``Density'' in the table)
instead of by presence alone adds 1.8, and smoothing the mode a further 0.6.
The readout's gain thus comes from both better localization and better scoring,
which together add 3.4 AP over the mean scored by presence alone.

\begin{table}[!tb]
  \centering
  \small
  \caption{Coordinate regression and pose score ablation for \modelname-S with a direct-token
  head at 240 tokens, using one smoothed-mode-selected checkpoint and COCO
  val2017 ground-truth boxes without flip testing. Density denotes the
  presence-weighted kernel score. Each row reports AP from the same checkpoint,
  varying only the coordinate regression and pose score methods.}
  \label{tab:gmm-readouts}
  \begin{tabular}{@{}llrr@{}}
    \toprule
    Coordinate regression & Pose score & AP & Latency (ms) \\
    \midrule
    EV & Presence & 76.2 & 1.2 \\
    Mode & Presence & 77.2 & 1.4 \\
    Mode & Density & 79.0 & 1.4 \\
    Smoothed mode & Density & \textbf{79.6} & 1.4 \\
    \bottomrule
  \end{tabular}
\end{table}

\paragraph{Architecture simplification.}
\Cref{tab:mse-heads} makes the same reduction in output resolution under the MSE heatmap objective.
Where the mixture loses 0.1 AP (\cref{tab:ablation-ladder}, row~7),
the coarse heatmap loses 15.8 AP when decoded by argmax and 6.9 when decoded by DARK~\cite{zhang2020dark}.
A rasterized heatmap depends on a high-resolution output far more than the mixture does.

\begin{table}[!tb]
  \centering
  \small
  \caption{Heatmap-head resolution with DINOv3-S and the MSE objective.
  Both heads use $256\times192$ inputs and COCO val2017 ground-truth boxes.
  DARK uses a Gaussian kernel of size 3 for the $16\times12$ grid and
  size 11 for the $64\times48$ grid. Each latency includes its indicated decoder.}
  \label{tab:mse-heads}
  \fitcolumn{\begin{tabular}{@{}lrrrr@{}}
    \toprule
    & \multicolumn{2}{c}{AP} & \multicolumn{2}{c}{Latency (ms)} \\
    \cmidrule(lr){2-3}\cmidrule(l){4-5}
    Head / output grid & Argmax & DARK & Argmax & DARK \\
    \midrule
    Deconv / $64\times48$ & \textbf{75.7} & \textbf{76.6} & 1.3 & 1.4 \\
    Direct token / $16\times12$ & 59.9 & 69.7 & 1.2 & 1.2 \\
    \bottomrule
  \end{tabular}}
\end{table}

\Cref{sec:heatmap-target-bandwidth} examines how sensitive MSE heatmap training is to the target bandwidth, keypoint by keypoint.

\FloatBarrier

\subsection{Comparison with the state of the art}
\label{sec:exp-topdown}

\begin{figure}[!tb]
  \centering
  \includegraphics[width=\linewidth]{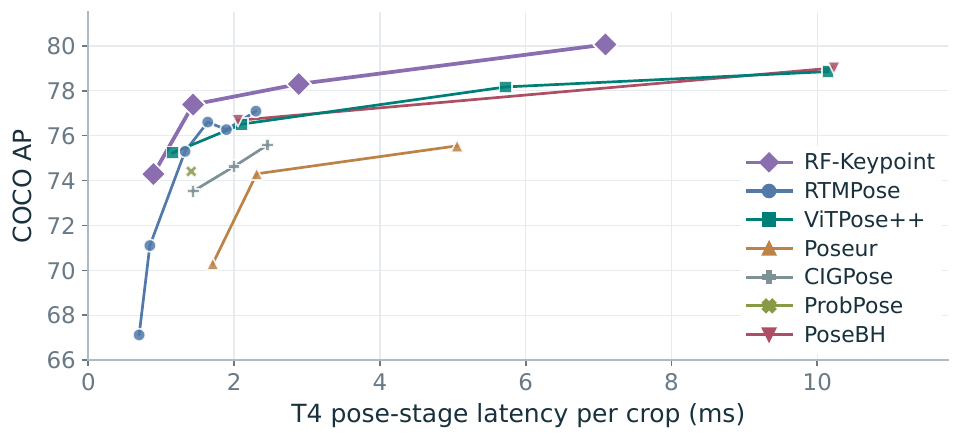}
  \caption{COCO det56 AP versus T4 pose-stage latency, excluding the detector.}
  \label{fig:exp-topdown-pareto}
\end{figure}

\paragraph{COCO.}
\Cref{tab:exp-coco} and \cref{fig:exp-topdown-pareto} compare AP and pose-stage latency on det56.
Every \modelname model lies on the accuracy--latency Pareto frontier of the models we measured.
\Cref{tab:exp-det70} compares \modelname with Sapiens~\cite{khirodkar2024sapiens} on det70, with FLOPs in place of latency,
because Sapiens is far outside the real-time range.
Sapiens' COCO and COCO-WholeBody checkpoints and their AP come from its repository~\cite{sapiensposemodels}, not its paper,
and our measurements reproduce that AP to within 0.2.
With flip testing for both (ours is described in \cref{app:flip-testing}),
\modelname-L at 576 tokens edges out Sapiens-2B (82.4 vs.\ 82.2 AP) with 40$\times$ fewer FLOPs per crop.
The Sapiens2 paper~\cite{khirodkar2026sapiens2} reports no COCO or COCO-WholeBody results, so we compare with Sapiens.

\begin{table}[!tb]
\centering
\caption{COCO body AP with det56 boxes, grouped by latency.
Baseline rows are our measurements of the released checkpoints.
Latency and AP (no flip) come from the same timed engine.
AP (flip) is measured with flip testing, which doubles the latency, in each method's native implementation.
Bold marks the best AP in each column within each group. Extra pose data abbreviations are defined in \Cref{tab:pose-data-key}.}
\label{tab:exp-coco}

\cmptablesetup
\resizebox{\linewidth}{!}{\begin{tabular*}{\cmptablewidth}{@{\extracolsep{\fill}}l@{\hspace{6pt}}c@{\hspace{6pt}}crrrrr@{}}
\toprule
Model & Resolution & \shortstack{Extra pose\\data} & \shortstack{Params\\(M)} & \shortstack{FLOPs\\(G)} & \shortstack{Latency\\(ms)} & \shortstack{AP\\(no flip)} & \shortstack{AP\\(flip)} \\
\midrule
\multicolumn{8}{l}{\textit{$t\leq 1.0\,\mathrm{ms}$}} \\
\addlinespace[2pt]
RTMPose-T & $256\times192$ & AIC & 3 & 0.4 & 0.7 & 67.1 & 68.5 \\
RTMPose-S & $256\times192$ & AIC & 5 & 0.7 & 0.8 & 71.1 & 72.2 \\
\modelname-N & 240~tok. & No & 6 & 1.6 & 0.9 & \textbf{74.3} & \textbf{74.6} \\
\midrule
\multicolumn{8}{l}{\textit{$1.0<t\leq 2.0\,\mathrm{ms}$}} \\
\addlinespace[2pt]
ViTPose-S & $256\times192$ & No & 22 & 5.3 & 1.1 & 73.0 & 73.8 \\
ViTPose++-S & $256\times192$ & V6 & 24 & 5.6 & 1.2 & 75.2 & 75.8 \\
RTMPose-M & $256\times192$ & AIC & 14 & 1.9 & 1.3 & 75.3 & 75.7 \\
CIGPose-M & $256\times192$ & AIC & 14 & 1.9 & 1.4 & 73.5 & 74.5 \\
\modelname-S & 240~tok. & No & 22 & 5.8 & 1.4 & \textbf{77.4} & \textbf{77.7} \\
ProbPose-S & $256\times192$ & No & 32 & 6.2 & 1.4 & 74.4 & 75.1 \\
RTMPose-M & $384\times288$ & AIC & 14 & 4.3 & 1.6 & 76.6 & 77.0 \\
Poseur-MBV2 & $256\times192$ & No & 11 & 0.5 & 1.7 & 70.3 & 71.9 \\
RTMPose-L & $256\times192$ & AIC & 28 & 4.2 & 1.9 & 76.3 & 76.5 \\
CIGPose-L & $256\times192$ & AIC & 28 & 4.2 & 2.0 & 74.6 & 75.3 \\
\midrule
\multicolumn{8}{l}{\textit{$2.0<t\leq 4.0\,\mathrm{ms}$}} \\
\addlinespace[2pt]
PoseBH-B & $256\times192$ & V6 & 90 & 18.5 & 2.1 & 76.7 & 77.3 \\
ViTPose++-B & $256\times192$ & V6 & 86 & 17.1 & 2.1 & 76.5 & 77.0 \\
ViTPose-B & $256\times192$ & No & 86 & 17.1 & 2.1 & 75.4 & 75.8 \\
RTMPose-L & $384\times288$ & AIC & 28 & 9.3 & 2.3 & 77.1 & 77.3 \\
Poseur-R50 & $256\times192$ & No & 33 & 4.6 & 2.3 & 74.3 & 75.5 \\
CIGPose-L & $384\times288$ & AIC & 29 & 9.4 & 2.5 & 75.6 & 76.1 \\
\modelname-M & 240~tok. & No & 100 & 25.7 & 2.9 & \textbf{78.3} & \textbf{78.8} \\
\midrule
\multicolumn{8}{l}{\textit{$4.0<t\leq 8.0\,\mathrm{ms}$}} \\
\addlinespace[2pt]
Poseur-W32 & $256\times192$ & No & 38 & 7.4 & 5.1 & 75.5 & 76.9 \\
ViTPose++-L & $256\times192$ & V6 & 307 & 59.8 & 5.7 & 78.2 & 78.6 \\
\modelname-L & 240~tok. & No & 328 & 83.5 & 7.1 & \textbf{80.1} & \textbf{80.1} \\
\midrule
\multicolumn{8}{l}{\textit{$8.0<t\leq 16.0\,\mathrm{ms}$}} \\
\addlinespace[2pt]
ViTPose++-H & $256\times192$ & V6 & 632 & 122.9 & 10.1 & 78.9 & 79.4 \\
PoseBH-H & $256\times192$ & V6 & 637 & 125.8 & 10.2 & 79.0 & 79.5 \\
\modelname-L & 576~tok. & No & 328 & 208.4 & 13.7 & \textbf{80.5} & \textbf{80.6} \\
\bottomrule
\end{tabular*}}
\end{table}
\begin{table}[!tb]
\centering
\caption{Comparison with Sapiens on det70 boxes, with and without flip testing.
Sapiens rows are our measurements of the released checkpoints.
Bold marks the best AP within each task. Data abbreviations are defined in \Cref{tab:pose-data-key}.}
\label{tab:exp-det70}
\cmptablesetup
\resizebox{\linewidth}{!}{\begin{tabular*}{\cmptablewidth}{@{\extracolsep{\fill}}l@{\hspace{6pt}}c@{\hspace{6pt}}crrrr@{}}
\toprule
Model & Resolution & \shortstack{Extra pose\\data} & \shortstack{Params\\(M)} & \shortstack{FLOPs\\(G)} & \shortstack{AP\\(no flip)} & \shortstack{AP\\(flip)} \\
\midrule
\multicolumn{7}{l}{\textit{COCO body}} \\
\addlinespace[2pt]
\modelname-N & 240~tok. & No & 6 & 1.6 & 75.8 & 76.2 \\
\modelname-S & 240~tok. & No & 22 & 5.8 & 79.1 & 79.3 \\
\modelname-M & 240~tok. & No & 100 & 25.7 & 80.3 & 80.5 \\
\modelname-L & 240~tok. & No & 328 & 83.5 & 81.9 & 82.0 \\
\modelname-L & 576~tok. & No & 328 & 208.4 & \textbf{82.2} & \textbf{82.4} \\
Sapiens-0.3B & $1024\times768$ & AIC+MPII+CP & 329 & 1607.2 & 78.9 & 79.6 \\
Sapiens-0.6B & $1024\times768$ & AIC+MPII+CP & 661 & 2931.8 & 80.6 & 81.2 \\
Sapiens-1B & $1024\times768$ & AIC+MPII+CP & 1169 & 4874.8 & 81.5 & 82.1 \\
Sapiens-2B & $1024\times768$ & AIC+MPII+CP & 2166 & 8514.0 & 81.6 & 82.2 \\
\midrule
\multicolumn{7}{l}{\textit{COCO-WholeBody overall}} \\
\addlinespace[2pt]
\modelname-N & 240~tok. & COCO & 6 & 1.6 & 62.4 & 62.9 \\
\modelname-S & 240~tok. & COCO & 22 & 5.9 & 67.8 & 68.6 \\
\modelname-M & 240~tok. & COCO & 101 & 25.8 & 71.0 & 71.6 \\
\modelname-L & 240~tok. & COCO & 329 & 83.6 & 73.9 & 74.3 \\
\modelname-L & 576~tok. & COCO & 329 & 208.9 & \textbf{75.6} & \textbf{75.9} \\
Sapiens-0.3B & $1024\times768$ & -- & 330 & 1611.6 & 60.4 & 62.0 \\
Sapiens-0.6B & $1024\times768$ & -- & 661 & 2936.1 & 68.3 & 69.5 \\
Sapiens-1B & $1024\times768$ & -- & 1169 & 4879.1 & 71.6 & 72.7 \\
Sapiens-2B & $1024\times768$ & -- & 2166 & 8518.4 & 73.8 & 74.5 \\
\bottomrule
\end{tabular*}}
\end{table}

\begin{figure}[!tb]
  \centering
  \includegraphics[width=\linewidth]{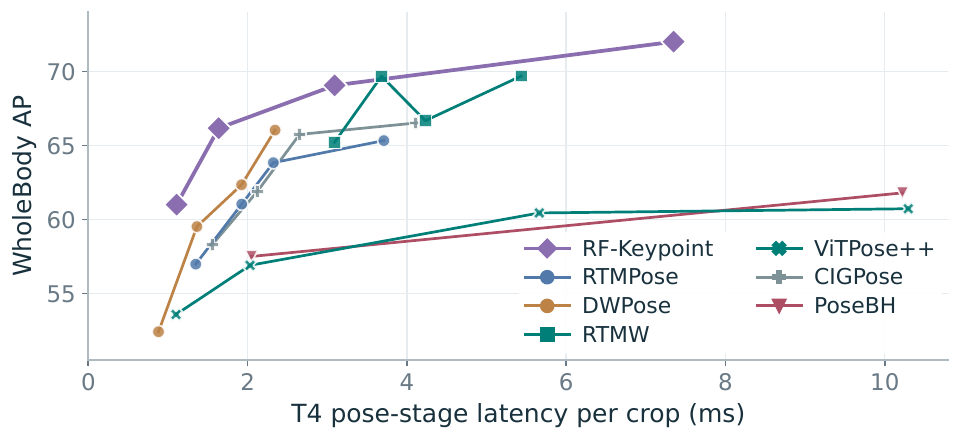}
  \caption{COCO-WholeBody det56 AP versus T4 pose-stage latency,
  excluding the detector.}
  \label{fig:exp-wholebody-pareto}
\end{figure}

\paragraph{COCO-WholeBody.}
\Cref{tab:exp-wholebody} and \cref{fig:exp-wholebody-pareto} make the same comparison on COCO-WholeBody.
Every model in the table uses COCO body supervision through pretraining or joint training.
DWPose~\cite{yang2023dwpose} adds UBody to its training set, RTMW~\cite{jiang2024rtmw} trains jointly on fourteen pose datasets,
and both use distillation.
\modelname uses no pose data beyond COCO and COCO-WholeBody, and every \modelname model is nonetheless on the Pareto frontier of the table.
\modelname-N (61.0 AP, 1.1\,ms) is above DWPose-M, and \modelname-S (66.2 AP, 1.6\,ms) above every DWPose model.
The ablation attributes 1.2 AP on COCO to replacing MAE with the foundation backbone (\cref{tab:ablation-ladder}),
so stronger general-purpose pretraining may make up for some of that pose data.
On det70, with flip testing for both, \modelname-L at 576 tokens surpasses Sapiens-2B by 1.4 AP (75.9 vs.\ 74.5, \cref{tab:exp-det70}).
\Cref{tab:exp-parts} (\cref{app:wholebody-resolution}) gives AP by body part.
For \modelname-L, going from 240 to 576 tokens adds 0.3 AP on the body and about 3 on each hand.

\begin{table}[!tb]
\centering
\caption{COCO-WholeBody overall AP with det56 boxes, grouped by latency, with the columns of \Cref{tab:exp-coco}.
Baseline rows are our measurements of the released checkpoints.
Bold marks the best AP in each column within each group.
Extra pose data abbreviations are defined in \Cref{tab:pose-data-key}.
Every model uses COCO body keypoint supervision, before transfer or during multi-dataset training; Body7, V6 and Cocktail14 contain COCO.}
\label{tab:exp-wholebody}

\cmptablesetup
\resizebox{\linewidth}{!}{\begin{tabular*}{\cmptablewidth}{@{\extracolsep{\fill}}l@{\hspace{6pt}}c@{\hspace{6pt}}crrrrr@{}}
\toprule
Model & Resolution & \shortstack{Extra pose\\data} & \shortstack{Params\\(M)} & \shortstack{FLOPs\\(G)} & \shortstack{Latency\\(ms)} & \shortstack{AP\\(no flip)} & \shortstack{AP\\(flip)} \\
\midrule
\multicolumn{8}{l}{\textit{$t\leq 1.0\,\mathrm{ms}$}} \\
\addlinespace[2pt]
DWPose-S & $256\times192$ & COCO+AIC+UBody & 8 & 0.9 & 0.9 & \textbf{52.4} & \textbf{53.8} \\
\midrule
\multicolumn{8}{l}{\textit{$1.0<t\leq 2.0\,\mathrm{ms}$}} \\
\addlinespace[2pt]
\modelname-N & 240~tok. & COCO & 6 & 1.6 & 1.1 & 61.0 & 61.7 \\
ViTPose++-S & $256\times192$ & V6 & 24 & 5.7 & 1.1 & 53.6 & 54.4 \\
RTMPose-M & $256\times192$ & COCO+AIC & 18 & 2.2 & 1.3 & 57.0 & 58.2 \\
DWPose-M & $256\times192$ & COCO+AIC+UBody & 18 & 2.2 & 1.4 & 59.5 & 60.6 \\
CIGPose-M & $256\times192$ & COCO+AIC & 19 & 2.3 & 1.6 & 58.3 & 59.8 \\
\modelname-S & 240~tok. & COCO & 22 & 5.9 & 1.6 & \textbf{66.2} & \textbf{66.9} \\
DWPose-L & $256\times192$ & Body7+UBody & 33 & 4.5 & 1.9 & 62.3 & 63.1 \\
RTMPose-L+UBody & $256\times192$ & COCO+AIC+UBody & 33 & 4.5 & 1.9 & 61.0 & 62.1 \\
ViTPose++-B & $256\times192$ & V6 & 90 & 18.6 & 2.0 & 56.9 & 57.2 \\
PoseBH-B & $256\times192$ & V6 & 90 & 18.6 & 2.0 & 57.5 & 57.9 \\
\midrule
\multicolumn{8}{l}{\textit{$2.0<t\leq 4.0\,\mathrm{ms}$}} \\
\addlinespace[2pt]
CIGPose-L+UBody & $256\times192$ & COCO+AIC+UBody & 34 & 4.6 & 2.1 & 61.9 & 63.1 \\
DWPose-L & $384\times288$ & Body7+UBody & 34 & 10.1 & 2.3 & 66.0 & 66.5 \\
RTMPose-L & $384\times288$ & COCO+AIC & 34 & 10.1 & 2.3 & 63.8 & 64.7 \\
CIGPose-L+UBody & $384\times288$ & COCO+AIC+UBody & 38 & 10.7 & 2.7 & 65.7 & 66.8 \\
\modelname-M & 240~tok. & COCO & 101 & 25.8 & 3.1 & 69.1 & 69.7 \\
RTMW-L & $256\times192$ & Cocktail14 & 57 & 7.9 & 3.1 & 65.2 & 66.1 \\
RTMPose-X+UBody & $384\times288$ & Body7+UBody & 57 & 18.1 & 3.7 & 65.3 & 65.9 \\
RTMW-L & $384\times288$ & Cocktail14 & 57 & 17.7 & 3.7 & \textbf{69.7} & \textbf{70.1} \\
\midrule
\multicolumn{8}{l}{\textit{$4.0<t\leq 8.0\,\mathrm{ms}$}} \\
\addlinespace[2pt]
CIGPose-X+UBody & $384\times288$ & Body7+UBody & 61 & 18.7 & 4.1 & 66.5 & 67.4 \\
RTMW-X & $256\times192$ & Cocktail14 & 92 & 13.1 & 4.2 & 66.7 & 67.2 \\
RTMW-X & $384\times288$ & Cocktail14 & 92 & 29.3 & 5.4 & 69.7 & 70.1 \\
ViTPose++-L & $256\times192$ & V6 & 309 & 61.7 & 5.7 & 60.4 & 60.6 \\
\modelname-L & 240~tok. & COCO & 329 & 83.6 & 7.3 & \textbf{72.0} & \textbf{72.4} \\
\midrule
\multicolumn{8}{l}{\textit{$8.0<t\leq 16.0\,\mathrm{ms}$}} \\
\addlinespace[2pt]
PoseBH-H & $256\times192$ & V6 & 637 & 125.9 & 10.2 & 61.8 & 62.0 \\
ViTPose++-H & $256\times192$ & V6 & 637 & 125.9 & 10.3 & 60.7 & 61.2 \\
\modelname-L & 576~tok. & COCO & 329 & 208.9 & 14.1 & \textbf{73.6} & \textbf{73.8} \\
\bottomrule
\end{tabular*}}
\end{table}

\paragraph{AP-10K.}
\Cref{tab:exp-ap10k} takes the same recipe beyond humans, to AP-10K.
We follow the protocol of ViTPose++~\cite{xu2022vitposepp} and PoseBH~\cite{jeong2025posebh},
evaluating on test split 1 with ground-truth boxes and flip testing.
\modelname trains on the AP-10K training split alone, from the foundation backbone, with checkpoints chosen on the validation split.
\modelname-L reaches 83.3 AP at 240 tokens and 84.1 at 576, above the best result we know of,
the 82.6 that its authors report for PoseBH-H in the official release~\cite{posebhrelease},
which like ViTPose++ trains jointly on six pose datasets.
Without flip testing, it still reaches 83.0 AP at 240 tokens.

\begin{table}[!tb]
\centering
\caption{AP-10K test split 1 with ground-truth boxes, grouped by latency, with the columns of \Cref{tab:exp-coco}.
\modelname trains on AP-10K alone.
ViTPose++ and PoseBH rows are our measurements of the released checkpoints.
Bold marks the best AP in each column within each group. V6 is defined in \Cref{tab:pose-data-key}.}
\label{tab:exp-ap10k}
\cmptablesetup
\resizebox{\linewidth}{!}{\begin{tabular*}{\cmptablewidth}{@{\extracolsep{\fill}}l@{\hspace{6pt}}c@{\hspace{6pt}}crrrrr@{}}
\toprule
Model & Resolution & \shortstack{Extra pose\\data} & \shortstack{Params\\(M)} & \shortstack{FLOPs\\(G)} & \shortstack{Latency\\(ms)} & \shortstack{AP\\(no flip)} & \shortstack{AP\\(flip)} \\
\midrule
\multicolumn{8}{l}{\textit{$t\leq 1.0\,\mathrm{ms}$}} \\
\addlinespace[2pt]
\modelname-N & 240~tok. & No & 6 & 1.6 & 0.9 & \textbf{67.0} & \textbf{67.8} \\
\midrule
\multicolumn{8}{l}{\textit{$1.0<t\leq 2.0\,\mathrm{ms}$}} \\
\addlinespace[2pt]
\modelname-S & 240~tok. & No & 22 & 5.8 & 1.4 & \textbf{75.6} & \textbf{76.7} \\
ViTPose++-B & $256\times192$ & V6 & 86 & 17.1 & 2.0 & 73.8 & 74.8 \\
\midrule
\multicolumn{8}{l}{\textit{$2.0<t\leq 4.0\,\mathrm{ms}$}} \\
\addlinespace[2pt]
PoseBH-B & $256\times192$ & V6 & 90 & 18.5 & 2.1 & 74.3 & 75.0 \\
\modelname-M & 240~tok. & No & 100 & 25.7 & 2.9 & \textbf{79.2} & \textbf{80.1} \\
\midrule
\multicolumn{8}{l}{\textit{$4.0<t\leq 8.0\,\mathrm{ms}$}} \\
\addlinespace[2pt]
ViTPose++-L & $256\times192$ & V6 & 307 & 59.8 & 5.6 & 79.7 & 80.4 \\
\modelname-L & 240~tok. & No & 328 & 83.5 & 7.1 & \textbf{83.0} & \textbf{83.3} \\
\midrule
\multicolumn{8}{l}{\textit{$8.0<t\leq 16.0\,\mathrm{ms}$}} \\
\addlinespace[2pt]
PoseBH-H & $256\times192$ & V6 & 637 & 125.8 & 10.2 & 82.1 & 82.6 \\
ViTPose++-H & $256\times192$ & V6 & 632 & 122.9 & 10.2 & 81.7 & 82.4 \\
\modelname-L & 576~tok. & No & 328 & 208.4 & 13.9 & \textbf{83.9} & \textbf{84.1} \\
\bottomrule
\end{tabular*}}
\end{table}

\FloatBarrier

\subsection{Comparison with one-stage methods}
\label{sec:exp-f1}

\begin{table*}[!tb]
\centering
\caption{End-to-end COCO body pose results,
grouped by one-stage model size.
Baseline rows are our measurements of the released checkpoints.
T4 latency and F1 use the F1@mOKS-maximizing confidence threshold.
F1@50 and F1@95 are the F1 scores at OKS thresholds of 0.50 and 0.95, at that same confidence threshold, and AP is computed over all detections.
For RF-DETR + \modelname, latency is the mean over all 5,000 COCO validation images, including images with no detected people.
O365 denotes Objects365~\cite{shao2019objects365} detection pretraining.
\modelname parameters include both networks. FLOPs are averaged per image at the same threshold.
GFLOPs count one operation per multiply--accumulate.
All \modelname models are run with 240 tokens per crop.
Bold marks the best F1 within each group. Extra pose data abbreviations are defined in \Cref{tab:pose-data-key}.}
\label{tab:exp-f1}
\cmptablesetup
\resizebox{\linewidth}{!}{\begin{tabular*}{\cmptablewidewidth}{@{\extracolsep{\fill}}llcrrrrrrr@{}}
\toprule
Model & Detector & \shortstack{Extra pose\\data} & \shortstack{Params\\(M)} & \shortstack{GFLOPs\\per image} & \shortstack{Latency\\(ms)} & AP & F1@mOKS & F1@50 & F1@95 \\
\midrule
\multicolumn{10}{l}{\textit{Nano / Tiny}} \\
\addlinespace[2pt]
YOLO26-N & Integrated & -- & 3 & 4.2 & 1.8 & 56.3 & 62.3 & 81.8 & 15.8 \\
\modelname-N & RF-DETR Femto (O365) & No & 14 & 6.6 & 2.6 & 72.9 & \textbf{74.1} & \textbf{86.3} & \textbf{34.3} \\
DETRPose-N (O365) & Integrated & No & 4 & 4.7 & 2.7 & 57.2 & 62.5 & 81.1 & 16.9 \\
RTMO-T & Integrated & Body7 & 7 & 3.9 & 3.3 & 57.4 & 64.0 & 82.7 & 19.0 \\
\midrule
\multicolumn{10}{l}{\textit{Small}} \\
\addlinespace[2pt]
YOLO26-S & Integrated & -- & 10 & 13.3 & 2.9 & 62.5 & 67.8 & 85.4 & 21.3 \\
\modelname-S & RF-DETR Nano (O365) & No & 52 & 24.9 & 4.1 & 77.7 & \textbf{78.3} & \textbf{89.4} & \textbf{40.1} \\
RTMO-S & Integrated & Body7 & 10 & 12.7 & 4.1 & 68.6 & 73.1 & 87.7 & 29.4 \\
RTMO-S & Integrated & No & 10 & 12.7 & 4.2 & 67.7 & 72.2 & 87.8 & 27.3 \\
DETRPose-S (O365) & Integrated & No & 12 & 16.6 & 5.2 & 67.0 & 70.5 & 86.2 & 26.6 \\
ECPose-S & Integrated & No & 10 & 26.6 & 5.7 & 68.9 & 72.2 & 87.1 & 27.3 \\
ECPose-S (O365) & Integrated & No & 10 & 26.6 & 5.7 & 69.7 & 73.0 & 88.0 & 28.3 \\
\midrule
\multicolumn{10}{l}{\textit{Medium}} \\
\addlinespace[2pt]
YOLO26-M & Integrated & -- & 22 & 40.4 & 5.0 & 68.3 & 73.0 & 88.3 & 27.9 \\
RTMO-M & Integrated & No & 23 & 32.2 & 5.8 & 71.1 & 74.8 & 89.2 & 31.0 \\
RTMO-M & Integrated & Body7 & 23 & 32.2 & 5.9 & 72.7 & 76.1 & 89.2 & 33.9 \\
\modelname-M & RF-DETR Nano (O365) & No & 130 & 55.6 & 6.5 & 78.9 & \textbf{79.2} & \textbf{89.6} & \textbf{42.1} \\
DETRPose-M (O365) & Integrated & No & 21 & 33.6 & 7.7 & 69.4 & 72.3 & 87.3 & 28.1 \\
ECPose-M (O365) & Integrated & No & 20 & 46.0 & 8.9 & 73.1 & 75.5 & 89.4 & 32.7 \\
ECPose-M & Integrated & No & 20 & 46.0 & 9.0 & 72.4 & 75.0 & 89.1 & 32.2 \\
\midrule
\multicolumn{10}{l}{\textit{Large}} \\
\addlinespace[2pt]
YOLO26-L & Integrated & -- & 26 & 50.6 & 6.4 & 70.0 & 74.1 & 89.2 & 29.9 \\
RTMO-L & Integrated & Body7 & 45 & 68.1 & 7.7 & 74.9 & \textbf{77.5} & \textbf{90.2} & \textbf{36.3} \\
RTMO-L & Integrated & No & 45 & 68.1 & 7.8 & 72.5 & 75.8 & 88.9 & 33.8 \\
ECPose-L (O365) & Integrated & No & 34 & 78.3 & 10.9 & 74.4 & 76.4 & 89.7 & 34.0 \\
DETRPose-L (O365) & Integrated & No & 33 & 53.5 & 11.1 & 72.5 & 75.1 & 88.7 & 32.9 \\
\midrule
\multicolumn{10}{l}{\textit{XL}} \\
\addlinespace[2pt]
YOLO26-X & Integrated & -- & 58 & 111.5 & 11.4 & 71.5 & 75.3 & 89.7 & 31.6 \\
ECPose-X (O365) & Integrated & No & 51 & 108.6 & 12.6 & 75.9 & 77.8 & \textbf{90.4} & 36.4 \\
ECPose-X & Integrated & No & 51 & 108.6 & 12.8 & 74.8 & 76.9 & 90.2 & 34.5 \\
\modelname-L & RF-DETR Nano (O365) & No & 359 & 144.9 & 14.1 & 80.7 & \textbf{80.7} & 90.1 & \textbf{46.1} \\
DETRPose-X (O365) & Integrated & No & 73 & 119.8 & 17.3 & 73.3 & 75.9 & 88.9 & 34.4 \\
\bottomrule
\end{tabular*}}
\end{table*}

\paragraph{F1@mOKS.}
\label{sec:f1_moks}
A practitioner deploying a two-stage pipeline chooses a confidence threshold for its detections.
The threshold trades precision against recall, and it also sets the latency, because the pose stage runs only on the detections that are kept.
Comparisons with one-stage models often do not measure accuracy and latency at the same threshold.
RTMO~\citep{lu2024rtmo}, for example, times two-stage models on images grouped by their number of people and reports AP as their accuracy.
AP is computed over all detections, which is the slowest setting for a two-stage system, so that accuracy and that latency come from different operating points.

We compare one- and two-stage methods with F1@mOKS instead,
the F1 score at a given confidence threshold, averaged over the ten OKS thresholds from $0.50$ to $0.95$.
We match the predictions that pass the threshold to the annotated people with the COCO protocol~\citep{lin2014coco,ronchi2017benchmarking},
which ignores predictions matched to crowd regions or to people without annotated keypoints,
and count true positives, false positives and false negatives over the validation set, so every unmatched prediction lowers precision.
Rex-Omni~\citep{jiang2025rexomni} reports F1 over the same OKS thresholds,
but its released evaluation code~\citep{rexomnieval} scores an image by the fraction of annotated people that some prediction matches, which does not penalize extra predictions.
The threshold that maximizes F1@mOKS is a good balance of precision and recall, one that a practitioner might select,
and the latency measured there is the latency they would then observe.
We report latency and accuracy for each system, selecting thresholds on COCO val2017, the set we report on.
Our two-stage system is RF-DETR~\citep{rfdetr} followed by \modelname,
with RF-DETR Femto~\citep{rfdetrrelease} for \modelname-N and RF-DETR Nano for the larger models.
We do not pair other top-down models with RF-DETR here, because on shared boxes \modelname has the highest AP in every latency group of \cref{tab:exp-coco}.
At the selected threshold, the pose stage runs on an average of 1.4 detections per image behind RF-DETR Femto and 1.5 behind RF-DETR Nano.
The number of retained detections sets the pose batch size. If none pass the threshold, we skip the pose stage.
Detections are filtered by the detector's confidence, before the pose stage runs,
and AP ranks them by that confidence multiplied by the pose score of \cref{sec:readout}.
A one-stage model uses its own confidence for both.

\begin{figure}[!tb]
  \centering
  \includegraphics[width=\linewidth]{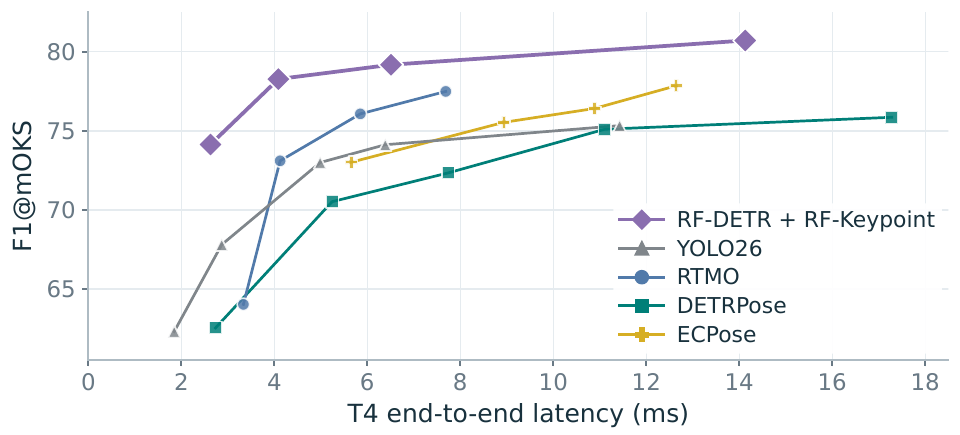}
  \caption{COCO F1@mOKS versus T4 end-to-end latency for RF-DETR + \modelname and one-stage pose estimators,
  at the F1@mOKS-maximizing confidence threshold.
  All \modelname configurations use RF-DETR Nano (O365), except the smallest,
  which uses RF-DETR Femto (also O365-pretrained).
  Where \Cref{tab:exp-f1} lists two checkpoints of a one-stage model, the more accurate one is plotted.}
  \label{fig:exp-bottomup-pareto}
\end{figure}

\paragraph{One-stage COCO.}
\Cref{tab:exp-f1} and \cref{fig:exp-bottomup-pareto} compare RF-DETR + \modelname with one-stage pose estimators.
All four \modelname systems lie on the accuracy--latency Pareto frontier.
\modelname-S reaches 78.3 F1@mOKS in 4.1\,ms,
which is above every one-stage model we measured, the most accurate of which, ECPose-X (O365)~\cite{liu2026edgecrafter}, reaches 77.8 in 12.6\,ms.
The next most accurate, RTMO-L (Body7), reaches 77.5 in 7.7\,ms.
Latency rises with the number of people in an image, but \modelname-S, -M and -L stay on the frontier at any number,
because each has a higher AP and a higher F1@mOKS than every one-stage model we measured.
In \cref{tab:exp-f1} each of our systems has the highest F1@mOKS of its group.
Its F1@50 ranges from 0.3 points below the group's best one-stage F1@50 to 3.6 points above it, while its F1@95 is 8.2 to 15.3 points above the best one-stage F1@95,
which suggests that tighter keypoint localization accounts for much of the gain.
The AP in \cref{tab:exp-f1} is computed over all detections, so a two-stage system does not reach it at the listed latency.

\FloatBarrier

\section{Conclusion}
\label{sec:conclusion}

\modelname shows that a pose estimator can be accurate and fast without being tied to a domain.
It combines a general-purpose foundation backbone, a per-keypoint Gaussian mixture trained by maximum likelihood,
a readout and a pose score computed from the mixture's parameters, and crops batched at their own aspect ratio.
With that recipe, \modelname lies along the accuracy--latency Pareto frontier of COCO, COCO-WholeBody, and AP-10K
over two orders of magnitude of FLOPs, setting a new state of the art on all three benchmarks.
Behind an RF-DETR detector it is also on the end-to-end accuracy--latency frontier on COCO, with \modelname-S exceeding the best one-stage F1@mOKS we measured.
Its densities are per-keypoint marginals, not a joint density over the pose.
Modeling keypoints jointly and using the densities downstream are natural next steps.

\SupplementFloatBarrier

\StatementPageBreak
\section*{AI Disclosure}
In this work, we used two LLM-based coding agents, Claude Code (Anthropic) and Codex (OpenAI), to implement the method,
to run the training and evaluation jobs, and to help interpret the results.
Additionally, we used them to search and check related work, to generate the plots and tables,
to give feedback on the manuscript, and to draft and edit its text.
We have not used them for synthetic data, dataset creation or annotation.
The research ideas, the design of the experiments and the claims are our own, and the agents' feedback helped us refine them.
We have reviewed all AI-assisted work and take responsibility for the final content of this work,
including text, claims and artifacts produced with the aid of generative AI.

\clearpage

\maketitlesupplementary
\appendix
\crefalias{section}{appendix}
\crefalias{subsection}{appendix}
\crefalias{subsubsection}{appendix}
\crefalias{subappendix}{appendix}
\crefalias{subsubappendix}{appendix}
\counterwithin{equation}{section}
\setcounter{figure}{0}\renewcommand{\thefigure}{S\arabic{figure}}\renewcommand{\theHfigure}{S\arabic{figure}}
\setcounter{table}{0}\renewcommand{\thetable}{S\arabic{table}}\renewcommand{\theHtable}{S\arabic{table}}
\section{Architecture details}
\label{app:architecture}

\begin{table}[t]
  \centering
  \fitcolumn{\begin{tabular}{@{}llrrrc@{}}
    \toprule
    Model & Backbone & Width & Depth & Heads & Extra transformer layers \\
    \midrule
    \modelname-N & PE-Spatial-Tiny/16 & 192  & 12 & 3  & 0 \\
    \modelname-S & DINOv3 ViT-S/16    & 384  & 12 & 6  & 0 \\
    \modelname-M & DINOv3 ViT-B/16    & 768  & 12 & 12 & 2 \\
    \modelname-L & DINOv3 ViT-L/16    & 1024 & 24 & 16 & 2 \\
    \bottomrule
  \end{tabular}}
  \caption{\modelname model sizes.}
  \label{tab:backbones}
\end{table}

\begin{table}[t]
  \centering
  \fitcolumn{\begin{tabular}{@{}rllr@{}}
    \toprule
    Tokens $N$ & Grids (patches) & Input sizes (pixels) & Extension \\
    \midrule
    144 & $12\times12$, $16\times9$, $18\times8$   & $192\times192$, $256\times144$, $288\times128$ & 15.4\% \\
    240 & $16\times15$, $20\times12$, $24\times10$ & $256\times240$, $320\times192$, $384\times160$ & 12.9\% \\
    400 & $20\times20$, $25\times16$, $40\times10$ & $320\times320$, $400\times256$, $640\times160$ & 17.1\% \\
    576 & $24\times24$, $32\times18$, $36\times16$ & $384\times384$, $512\times288$, $576\times256$ & 15.4\% \\
    \bottomrule
  \end{tabular}}
  \caption{Patch grids per token budget, as height $\times$ width; each non-square grid is also used transposed.
  Extension is the mean share of a crop that lies outside the enlarged box, over the person boxes of COCO val2017;
  a fixed $256\times192$ crop gives 33.5\%.}
  \label{tab:grids}
\end{table}

\Cref{tab:backbones} lists the four models and \cref{tab:grids} the patch grids of each token budget (\cref{sec:architecture}).
Because position is encoded with rotary embeddings computed from each crop's own grid,
the crops in a mixed batch differ only in their token positions;
PE's additional learned absolute embedding is interpolated to the grid.
We keep the CLS token and the $N$ patch tokens and drop DINOv3's register tokens at the output.
The extra transformer layers of \modelname-M and \modelname-L follow the backbone's final normalization.
They have the shape of the backbone's last block but are freshly initialized,
and they attend over the CLS and patch tokens with the same rotary positions.

\section{Mixture model, readout and scoring}
\label{app:methods-draft}

\subsection{Gaussian mixture model}
\label{sec:a_gmm}

For every keypoint, \modelname predicts a continuous density over the crop: a
Gaussian mixture with one component per patch token. This subsection defines
the mixture, shows how its components are evaluated, and gives the training
objective. We describe a single crop and a single keypoint $k$, and drop the
index $k$ where it is not needed.

\paragraph{Coordinates.}
Token $m \in \{1,\dots,N\}$ of the $h \times w$ grid sits at
$\g_m = (j_m, i_m)^\top \in \R^2$, its column and row index. The mixture is
defined in these \emph{cell} coordinates. Keypoints are reported in
\emph{normalized crop} coordinates,
\begin{equation}
  \tilde{\x} = \mathbf{S}^{-1}\x, \qquad
  \mathbf{S} = \operatorname{diag}(s_x, s_y) = \operatorname{diag}(w-1,\; h-1),
  \label{eq:scale}
\end{equation}
in which the first and last cell centers map to $0$ and $1$ along each axis.
The unit length is the distance between the outermost cell centers, $w-1$
and $h-1$ cells, rather than the grid size $w$ and $h$, following unbiased
data processing (UDP)~\citep{huang2020udp}. With $w$ as the unit, cell centers
sit at $(j + \tfrac{1}{2})/w$, and a point maps to different normalized
coordinates on grids of different sizes or after a horizontal flip unless a
half-cell offset is corrected. With $w-1$, resizing between grids and flipping
are exact affine maps of the normalized coordinates, which matters because the
grid changes with the aspect ratio of the crop and the token budget.

\paragraph{Components.}
For keypoint $k$, the keypoint head (\cref{sec:architecture}) predicts six
numbers per token, $\theta_m = (\ell_m, \delta_{m,x}, \delta_{m,y}, a_m, b_m,
c_m)$, which define the component's weight, mean and precision:
\begin{equation}
  \begin{aligned}
  w_m &= \frac{\exp(\ell_m)}{\sum_{m'=1}^{N} \exp(\ell_{m'})}, \qquad
  \bmu_m = \g_m + \bdelta_m, \\
  \Lm_m &= \begin{pmatrix} e^{a_m} & 0 \\ b_m & e^{c_m} \end{pmatrix},
  \quad
  \bLambda_m = \Lm_m \Lm_m^\top = \bSigma_m^{-1}.
  \end{aligned}
  \label{eq:components}
\end{equation}
The weights are a softmax over all tokens. Each mean is anchored at its own
token, so a token votes for a location near itself, while the unbounded offset
$\bdelta_m$ gives sub-cell precision and lets a token point elsewhere when
useful. The precision is parameterized by its Cholesky factor $\Lm_m$, with the
diagonal predicted in log space, so $\bLambda_m$ is symmetric positive definite
for every network output without clamping. The density of the keypoint is the
mixture
\begin{equation}
  p(\x) = \sum_{m=1}^{N} w_m\, \N\!\left(\x;\, \bmu_m,\, \bSigma_m\right).
  \label{eq:mixture}
\end{equation}

Training and the readout evaluate $\log \N(\x; \bmu_m, \bSigma_m)$ for every
component many times; \cref{app:component} shows how the Cholesky
parameterization makes this cheap and numerically stable, with no matrix
inverse or determinant.

\paragraph{Annotated keypoints.}
Each ground-truth keypoint carries a binary weight $v_k$, derived from the
annotation: $v_k = 1$ when the keypoint is annotated, with COCO visibility flag
$\mathrm{vis}_k \in \{1, 2\}$ (occluded or visible), and lies inside
the crop; otherwise $v_k = 0$.

\paragraph{Likelihood in normalized coordinates.}
Ground-truth locations $\tilde{\y}_k$ are given in normalized crop coordinates,
whereas \eqref{eq:mixture} is a density over cell coordinates. Since
$\y = \mathbf{S}\tilde{\y}$, changing variables multiplies the density by
$|\det \mathbf{S}| = s_x s_y$:
\begin{equation}
  -\log \tilde{p}_k(\tilde{\y}_k) = -\log p_k(\mathbf{S}\tilde{\y}_k) - \log (s_x s_y).
  \label{eq:jacobian}
\end{equation}
The correction is constant for a given grid, so it does not change the
gradients. It makes the loss a log-likelihood in normalized crop coordinates,
whose values are comparable across crop shapes and token budgets
(\cref{sec:architecture}), as needed for validation and model comparison.

\paragraph{Presence and occlusion.}
The presence head predicts a logit $n_k$ per keypoint, with
$\lambda_k = \sigma(n_k)$ the probability that keypoint $k$ is present, and the
occlusion head a logit $o_k$. The presence classifier is separate from the
mixture weights, so the mixture remains the density of the location given that
the keypoint is present.

\paragraph{Objective.}
The loss for keypoint $k$ of one instance has three terms. The first is the
negative log-likelihood of the ground truth under the mixture, for annotated
keypoints only ($v_k = 1$, visible or occluded),
\begin{equation}
  \ell^{\mathrm{NLL}}_k = -\,v_k \log \tilde{p}_k(\tilde{\y}_k).
  \label{eq:a_loss_nll}
\end{equation}
The second is a binary cross-entropy that trains $\lambda_k$ toward $1$ for
$v_k = 1$ and toward $0$ for $v_k = 0$,
\begin{equation}
  \ell^{\mathrm{presence}}_k = -\,v_k \log \lambda_k - (1 - v_k) \log (1 - \lambda_k).
  \label{eq:a_loss_presence}
\end{equation}
The third is a binary cross-entropy on annotated keypoints, zero for
unannotated ones whose occlusion state is unknown,
\begin{equation}
  \ell^{\mathrm{occlusion}}_k = -\,[\mathrm{vis}_k = 1] \log \sigma(o_k) - [\mathrm{vis}_k = 2] \log \bigl(1 - \sigma(o_k)\bigr).
  \label{eq:a_loss_occlusion}
\end{equation}
For one instance, the loss is
\begin{equation}
  \mathcal{L} = \frac{1}{K} \sum_{k=1}^{K}
  \Bigl[
    \ell^{\mathrm{NLL}}_k + \ell^{\mathrm{presence}}_k
    + \ell^{\mathrm{occlusion}}_k
  \Bigr],
  \label{eq:a_loss}
\end{equation}
averaged over the instances of a batch. The normalization is by the number of
keypoint slots $K$, so every slot contributes on the same scale.

There is no auxiliary coordinate-regression term. The weights, offsets and
covariances are shaped by the likelihood alone, so each component's spread is a
learned statement of uncertainty.

\subsection{Density-based readout}
\label{sec:a_readout}

The network predicts, for each keypoint, a density over its location
\eqref{eq:mixture}. A pose needs a single location per keypoint, so the readout
must choose a point $\hat{\x}$ from that density. The choice should follow from
how the point is evaluated. Pose accuracy is measured by object keypoint
similarity (OKS)~\citep{ronchi2017benchmarking}, which scores a prediction at distance $r$
from the ground truth with a Gaussian kernel $\exp(-r^2 / 2\beta^2)$, whose
width $\beta$ grows with the size of the object and differs between
keypoints. The best point is the one that scores highest in expectation when
the true location is distributed as $p$. As before, we describe a single
keypoint and drop the index $k$.

\begin{figure}[t]
  \centering
  \begin{tikzpicture}
    \begin{axis}[
        width=\linewidth, height=4.6cm,
        xmin=-2.2, xmax=2.2, ymin=0, ymax=0.72,
        xlabel={$x$}, ylabel={$p(x)$},
        axis lines=left, samples=301, smooth,
        ytick={0,0.2,0.4,0.6}, xtick={-2,-1,0,1,2},
        every axis plot/.append style={thick},
      ]
      \def\s{0.35}
      \addplot[domain=-2.2:2.2, black]
        {0.5/(\s*sqrt(2*pi))*exp(-((x+1)^2)/(2*\s*\s))
         + 0.5/(\s*sqrt(2*pi))*exp(-((x-1)^2)/(2*\s*\s))};
      \addplot[dashed, blue] coordinates {(0,0) (0,0.66)};
      \node[blue, above] at (axis cs:0,0.64) {mean};
      \addplot[dotted, red] coordinates {(-1,0) (-1,0.66)};
      \addplot[dotted, red] coordinates {(1,0) (1,0.66)};
      \node[red, above] at (axis cs:-1,0.64) {mode};
      \node[red, above] at (axis cs:1,0.64) {mode};
    \end{axis}
  \end{tikzpicture}
  \caption{A two-component mixture ($w_1 = w_2 = \tfrac12$, $\mu = \pm 1$,
  $\sigma = 0.35$). The expected value lies between the modes, where the
  density is nearly zero; the mode is one of the peaks.}
  \label{fig:mean-vs-mode}
\end{figure}
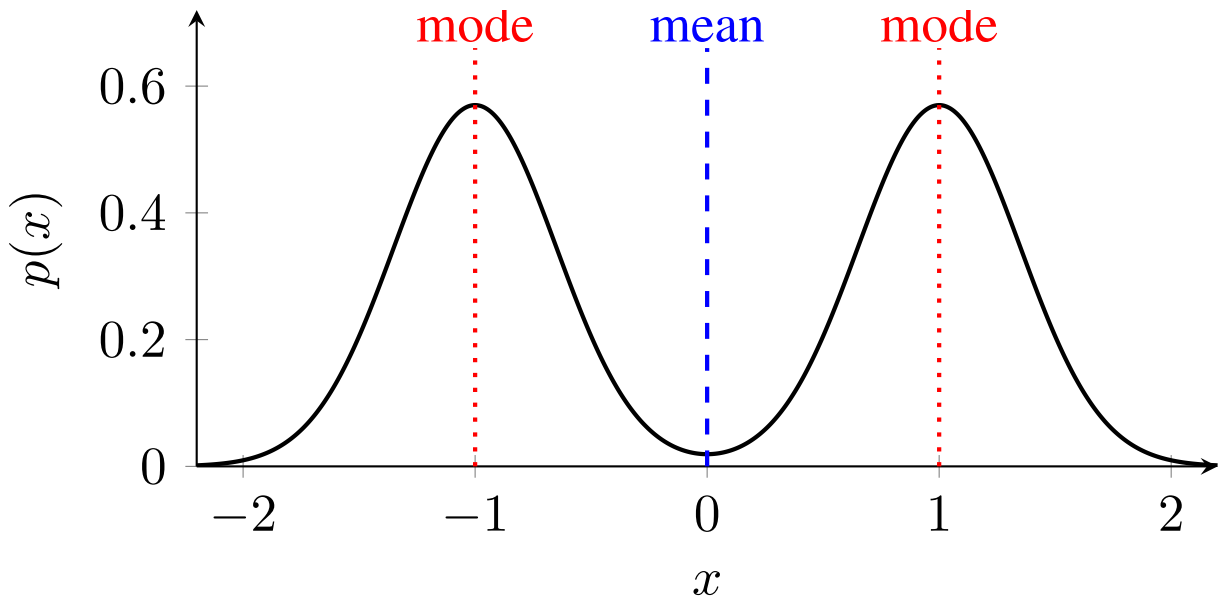

\paragraph{Expected value.}
The simplest point estimate is the mean of the mixture,
\begin{equation}
  \hat{\x}_{\mathrm{EV}} = \mathbb{E}_p[\x] = \sum_{m=1}^{N} w_m \bmu_m ,
  \label{eq:ev}
\end{equation}
which is exact, closed-form and costs $O(N)$ per keypoint. The mean minimizes
the expected squared error $\mathbb{E}_p \lVert \y - \x \rVert^2$, the
criterion of coordinate regression, but OKS is not a squared error: its kernel
saturates, so a large miss costs little more than a moderate one, and a
prediction gains only by being close to the truth. When the density is
multimodal, for example when a left and a right joint are confused or an
occluded joint has two plausible positions, the mean falls between the modes,
at a location of low density that no token voted for, and misses whichever mode
is correct (\cref{fig:mean-vs-mode}).

\paragraph{Mode.}
The mode is the most probable location,
\begin{equation}
  \hat{\x}_{\mathrm{mode}} = \argmax_{\x \in \R^2} p(\x).
  \label{eq:mode}
\end{equation}
It commits to one hypothesis: when the hypothesis is right the prediction is
close to the truth, and when it is wrong the prediction misses, whereas the
mean of a bimodal density misses in both cases. The density can be evaluated
anywhere in closed form, but the location of its maximum cannot. We seek a mode with
mean shift~\citep{fukunaga1975meanshift} in its form for Gaussian
mixtures~\citep{carreira2000mode}: each step moves the point to the average of
the component means, weighted by their precisions and by each component's share
of the density at the point,
\begin{equation}
  \begin{aligned}
  \x &\leftarrow \Bigl( \sum_{m=1}^{N} r_m(\x)\, \bLambda_m \Bigr)^{-1} \sum_{m=1}^{N} r_m(\x)\, \bLambda_m\, \bmu_m , \\
  r_m(\x) &= \frac{w_m\, \N(\x;\, \bmu_m,\, \bSigma_m)}{p(\x)} ,
  \end{aligned}
  \label{eq:mean-shift}
\end{equation}
and no step decreases the density~\citep{carreira2007gaussian}. We run $T = 3$
steps from the means of the $S = 8$ components with the highest weighted peaks
$w_m\, \N(\bmu_m;\, \bmu_m,\, \bSigma_m)$ and keep
the end point of highest density.

\begin{figure}[t]
  \centering
  \begin{tikzpicture}
    \begin{axis}[
        width=\linewidth, height=4.8cm,
        xmin=-2, xmax=2.6, ymin=0, ymax=1.75,
        xlabel={$x$}, ylabel={density},
        axis lines=left, samples=401, smooth,
        legend style={draw=none, at={(0.98,0.97)}, anchor=north east, font=\small},
        every axis plot/.append style={thick},
      ]
      \addplot[domain=-2:2.6, black]
        {0.2/(0.05*sqrt(2*pi))*exp(-((x+1)^2)/(2*0.05^2))
         + 0.8/(0.4*sqrt(2*pi))*exp(-((x-1)^2)/(2*0.4^2))};
      \addlegendentry{$p$}
      \addplot[domain=-2:2.6, blue, dashed]
        {0.2/(sqrt(0.05^2+0.3^2)*sqrt(2*pi))*exp(-((x+1)^2)/(2*(0.05^2+0.3^2)))
         + 0.8/(sqrt(0.4^2+0.3^2)*sqrt(2*pi))*exp(-((x-1)^2)/(2*(0.4^2+0.3^2)))};
      \addlegendentry{$p_\beta$, $\beta = 0.3$}
      \addplot[red, dotted] coordinates {(-1,0) (-1,1.62)};
      \node[red, right] at (axis cs:-1,1.5) {mode};
      \addplot[blue, dotted] coordinates {(1,0) (1,0.9)};
      \node[blue, above] at (axis cs:1,0.9) {smoothed mode};
    \end{axis}
  \end{tikzpicture}
  \caption{A narrow spike ($w = 0.2$, $\sigma = 0.05$) next to a broad mass
  ($w = 0.8$, $\sigma = 0.4$). The spike's peak is twice as high, so the mode
  sits on it. Smoothing with $\beta = 0.3$ lowers the spike's peak to $0.26$ and
  the broad peak only to $0.64$, so the smoothed mode, which maximizes the
  expected similarity \eqref{eq:expected-kernel}, moves to the broad mass.}
  \label{fig:smooth}
\end{figure}
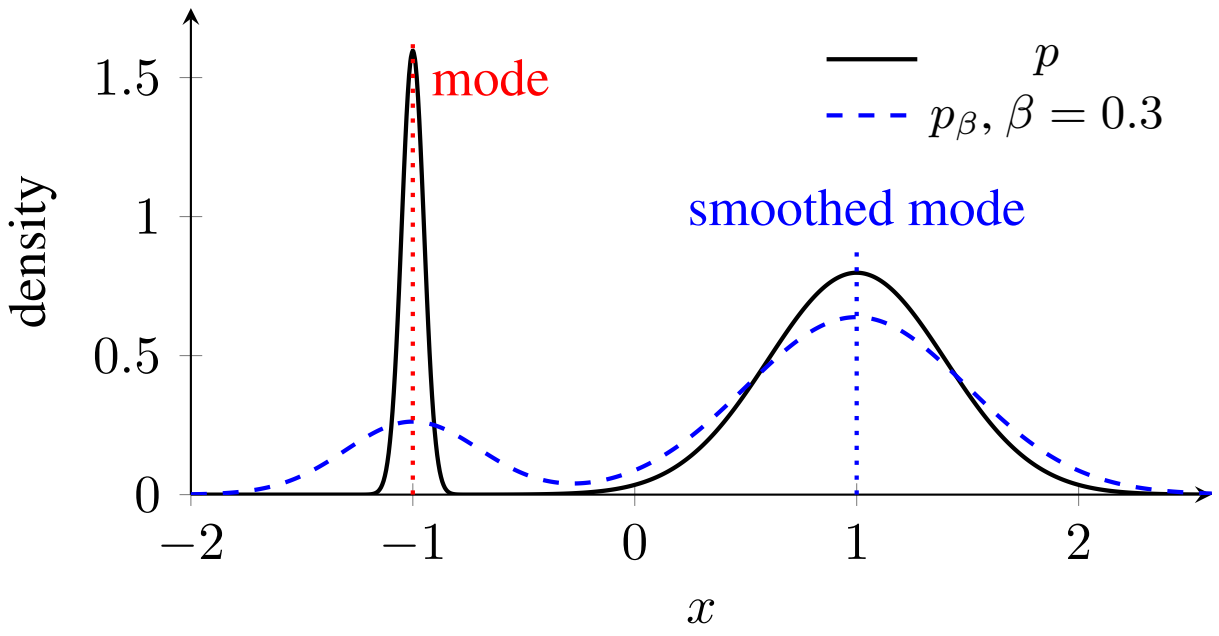

\paragraph{Smoothed mode.}
The mode maximizes the expected score only for a kernel of vanishing width. For
a kernel of finite width, the probability mass near a point matters, not only
the height of the density at it: a narrow component with a small weight can
have the highest peak and still carry little mass. The expected similarity of a
prediction $\x$ under the model's density is
\begin{equation}
  \begin{aligned}
  \mathbb{E}_{\y \sim p}\bigl[\phi_\beta(\x, \y)\bigr]
  &= \int p(\y)\, \exp\!\left( -\frac{\lVert \y - \x \rVert^2}{2 \beta^2} \right) d\y \\
  &= 2\pi\beta^2\, (p * \N_\beta)(\x),
  \end{aligned}
  \label{eq:expected-kernel}
\end{equation}
where $\phi_\beta$ is the OKS kernel, $\N_\beta = \N(\mathbf{0}, \beta^2
\mathbf{I})$ and $*$ denotes convolution: the kernel depends on $\y - \x$ only,
so the integral is a convolution of the density with a Gaussian. Convolving a
Gaussian with a Gaussian adds their covariances, so the smoothed density is the
same mixture with every component widened,
\begin{equation}
  p_\beta(\x) = (p * \N_\beta)(\x)
  = \sum_{m=1}^{N} w_m\, \N\!\left(\x;\, \bmu_m,\, \bSigma_m + \beta^2 \mathbf{I}\right),
  \label{eq:smoothed}
\end{equation}
and the prediction with the highest expected similarity is its mode,
\begin{equation}
  \hat{\x}_{\mathrm{smooth}}
  = \argmax_{\x}\, \mathbb{E}_{\y \sim p}\bigl[\phi_\beta(\x, \y)\bigr]
  = \argmax_{\x}\, p_\beta(\x).
  \label{eq:smoothed-mode}
\end{equation}
Since \eqref{eq:smoothed} is a Gaussian mixture of the same form as
\eqref{eq:mixture}, the same mean-shift search, with its starting points and
updates \eqref{eq:mean-shift} computed from the widened components, seeks a mode. The smoothed mode connects the two previous readouts.
As $\beta \to 0$ the kernel becomes a point mass and
$\hat{\x}_{\mathrm{smooth}} \to \hat{\x}_{\mathrm{mode}}$; as $\beta \to
\infty$, $\phi_\beta \approx 1 - \lVert \y - \x \rVert^2 / 2\beta^2$, so
maximizing the expected similarity approaches minimizing the expected squared
error, and $\hat{\x}_{\mathrm{smooth}} \to \hat{\x}_{\mathrm{EV}}$. The
kernel width chooses the point in between. In
\cref{fig:smooth}, smoothing moves the readout from a tall, narrow spike to the
broad component that carries most of the mass. Smoothing also merges nearby
modes and removes small spurious ones, which makes the readout more stable.

\paragraph{Kernel width from the expected error.}
OKS sets the kernel width per keypoint and per object as the product of the
object scale and a per-keypoint constant, which COCO derives from the spread of
repeated human annotations~\citep{ronchi2017benchmarking}. Such constants exist only for
the skeletons they were measured on, and they describe annotators rather than
the model. \modelname uses the same form,
\begin{equation}
  \beta_k^2 = \kappa_k^2\, s^2 ,
  \label{eq:bandwidth}
\end{equation}
but estimates $\kappa_k$ from its own errors:
\begin{itemize}
  \item $s = \sqrt{A / A_{\mathrm{crop}}}$ is the object scale, the square root
  of the object's area relative to the area of the crop window. $A$ is the
  area of the object's box before it is enlarged for context: the annotated box
  in training, and at inference the detected box, which is passed to the model
  together with the crop. (OKS itself uses the area of the annotated
  segmentation mask, which is not available at inference.)
  \item $\kappa_k$ is the per-axis standard deviation of keypoint $k$'s
  scale-normalized error, estimated during training from the model's own
  errors. After every training step, the mode \eqref{eq:mode} is read out for
  every annotated keypoint, its distance to the ground truth is divided by $s$,
  and half the mean squared distance, pooled over the training epoch, gives
  $\kappa_k^2$. The value saved with a checkpoint is fixed at inference
  (\cref{app:kappa}).
\end{itemize}
The readout thus maximizes the expected similarity at the precision the model
actually achieves on each keypoint: keypoints it localizes tightly are smoothed
little, and keypoints it typically misses by more are smoothed more. No
per-keypoint constant has to be supplied, so the same readout applies to any
skeleton. The kernel is isotropic in the geometry of the source image, so on a
non-square crop the widening in cell coordinates is anisotropic
(\cref{app:kappa}).

\subsection{Pose score}
\label{sec:a_scoring}

Besides keypoint locations, every predicted instance needs a confidence score.
Keypoint average precision ranks all predictions of a dataset by this score and
matches them to the ground truth by object keypoint
similarity~\citep{ronchi2017benchmarking},
\begin{equation}
  \begin{aligned}
  \mathrm{OKS} &= \frac{\sum_{k} [\mathrm{vis}_k > 0]\; \phi_{\beta_k}(\hat{\x}_k, \y_k)}{\sum_k [\mathrm{vis}_k > 0]}, \\
  \phi_{\beta}(\x, \y) &= \exp\!\left( -\frac{\lVert \y - \x \rVert^2}{2\beta^2} \right),
  \end{aligned}
  \label{eq:oks}
\end{equation}
the average kernel similarity over the keypoints annotated in the ground truth.
A ranking is best when predictions that will match well are scored above those
that will match poorly, so the ideal score is the OKS the prediction will
achieve. That value depends on the unknown ground truth. The pose score is
the model's estimate of it, built from the two things the model predicts about
each keypoint: where it is, as the mixture $p_k$, and whether it is present, as
the presence probability $\lambda_k$ (\cref{sec:a_gmm}).

\paragraph{Expected similarity per keypoint.}
For each keypoint, the similarity in the numerator of \eqref{eq:oks} is replaced
by its expectation under the predicted density, evaluated at the readout point,
\begin{equation}
  E_k = \mathbb{E}_{\y \sim p_k}\!\left[ \phi_{\beta_k}(\hat{\x}_k, \y) \right],
  \label{eq:expected-sim}
\end{equation}
with the same kernel width $\beta_k$ \eqref{eq:bandwidth} that smooths the
readout, a single kernel per keypoint. $E_k$ is the smoothed density at the
readout point up to a constant, $E_k = 2\pi\beta_k^2\, p_{k,\beta}(\hat{\x}_k)$
\eqref{eq:expected-kernel}, so it is available in closed form
(\cref{app:expected-sim}). It lies in $(0, 1]$ and approaches $1$ only when the
mixture concentrates tightly at $\hat{\x}_k$: components much wider than the
kernel lower it even at their own peak, and probability mass away from
$\hat{\x}_k$ lowers it further. Since the smoothed mode maximizes
\eqref{eq:expected-sim}, $E_k$ is the value of the objective that the readout
optimized.

\paragraph{Presence weighting.}
The indicator $[\mathrm{vis}_k > 0]$ in \eqref{eq:oks} is also unknown at
inference. It is replaced by its predicted probability $\lambda_k$, giving the
pose score
\begin{equation}
  \mathrm{score} = \frac{\sum_{k} \lambda_k\, E_k}{\sum_k \lambda_k},
  \label{eq:score}
\end{equation}
in which the numerator and the denominator of \eqref{eq:oks} are each replaced
by their expectations, treating presence and location as independent.
Keypoints the model believes absent carry little weight, so they neither raise
nor lower the score, just as unannotated keypoints do not enter OKS. There is
no presence threshold and no occlusion gate: every keypoint contributes in
proportion to its presence probability.
PersonLab~\citep{papandreou2018personlab} weights the expected OKS of each
keypoint by its presence in the same way, but averages over all keypoints
instead of normalizing by the total presence; CCNet~\citep{gu2024calibration}
normalizes by the total predicted visibility, following the form of OKS, as we do. When one model serves several object
classes, the sums run over the slots of the
instance's class only.

\paragraph{Fusion with the detector.}
\modelname is a top-down model: it runs on the boxes of an object detector, and
its score assumes that the box contains an object of the detected class. Whether
it does is what the detector's confidence $b \in [0, 1]$ measures, so the
reported confidence of an instance combines the two,
\begin{equation}
  \mathrm{confidence} = b \cdot \mathrm{score}.
  \label{eq:confidence}
\end{equation}
A pose that is localized well inside a spurious box is ranked low by $b$, and a
confidently detected object whose keypoints are uncertain is ranked low by the
score.

\paragraph{Flip testing.}
\phantomsection\label{app:flip-testing}%
Where we report flip-tested results, the model is also run on the mirrored
crop. The mirrored view's mixture is mapped back to the original crop: its
means are reflected, the off-diagonal entry $b_m$ of each Cholesky factor
changes sign, and left and right keypoints are exchanged. The components of
the two views are then pooled into one mixture of $2N$ components, with each
view carrying half the weight, and the readout and the pose score are computed
from the pooled mixture exactly as from a single view, with the two views'
presence probabilities averaged. The two views are thus combined as densities;
their coordinates are not averaged.

\paragraph{Pose NMS.}
The det56 boxes contain near-duplicate detections of the same person, so on
them we apply the greedy pose NMS that is standard in top-down
evaluation~\citep{xiao2018simple,vitposerelease}: poses are visited in order of
confidence, and a pose is dropped when its OKS with a pose already kept exceeds
$0.9$. Here too the model's own constants replace COCO's. The OKS between two
predicted poses uses, for keypoint $k$, a kernel of width $2\kappa_k$ times the
square root of the mean of the two boxes' areas, where the factor of two follows
the convention of the COCO evaluation code, and it averages over all keypoints.
We apply no pose NMS on ground-truth boxes, on the det70 boxes, or on RF-DETR detections.
Of the one-stage models in \cref{tab:exp-f1}, only RTMO uses NMS.

\section{Evaluating a Gaussian component}
\label{app:component}

Training evaluates every mixture component of every keypoint at the ground
truth, and the readout evaluates every component many times, so the cost and
stability of a single log-density matter. In its textbook form, with displacement
$\mathbf{d} = \x - \bmu_m$ from the component mean,
\begin{equation}
  \log \N(\x; \bmu_m, \bSigma_m)
  = -\tfrac{1}{2}\, \mathbf{d}^\top \bSigma_m^{-1} \mathbf{d}
    - \tfrac{1}{2} \log \det \bSigma_m - \log 2\pi ,
  \label{eq:logpdf-textbook}
\end{equation}
it requires the inverse and the determinant of every covariance, which is
wasteful at this scale and fragile when a component is nearly singular. A
network that predicted $\bSigma_m$, or $\bLambda_m$, entry by entry would also
have to keep it positive definite, and would still need a Cholesky
decomposition, or an inverse and a determinant, every time a component is
evaluated. \modelname instead predicts the Cholesky factor itself:
$\Lm_m$ in \eqref{eq:components} is the lower-triangular Cholesky factor of the
precision, $\bLambda_m = \Lm_m \Lm_m^\top$, with a positive diagonal
$e^{a_m}, e^{c_m}$, so every network output is a valid factor and the
decomposition never has to be computed. Two properties of a triangular factor
then remove both operations. The quadratic form becomes a squared length,
\begin{equation}
  \begin{aligned}
  \mathbf{d}^\top \bLambda_m \mathbf{d}
  &= \bigl\lVert \Lm_m^\top \mathbf{d} \bigr\rVert^2 = u^2 + v^2, \\
  \begin{pmatrix} u \\ v \end{pmatrix} &= \Lm_m^\top \mathbf{d}
  = \begin{pmatrix} e^{a_m} d_x + b_m d_y \\ e^{c_m} d_y \end{pmatrix},
  \end{aligned}
\end{equation}
a triangular matrix--vector product with no inverse, and the determinant of a
triangular matrix is the product of its diagonal, so
$\log \det \bLambda_m = 2 \log \det \Lm_m = 2(a_m + c_m)$ and
$\log \det \bSigma_m = -2(a_m + c_m)$, read directly from the network output
because the diagonal is predicted in log space. Substituting into
\eqref{eq:logpdf-textbook},
\begin{equation}
  \log \N(\x; \bmu_m, \bSigma_m) = -\tfrac{1}{2}\left(u^2 + v^2\right) + \left(a_m + c_m\right) - \log 2\pi ,
  \label{eq:logpdf}
\end{equation}
a handful of multiply-adds per component. Here $(u, v)$ is the displacement in
the component's whitened coordinates, in which the component is a standard
normal centered at the origin, so $u^2 + v^2$ is the squared Mahalanobis
distance of $\x$ from $\bmu_m$. At the mean, $u = v = 0$, so the component's
peak height is
\begin{equation}
  \N(\bmu_m; \bmu_m, \bSigma_m) = \frac{e^{a_m + c_m}}{2\pi},
  \label{eq:peak}
\end{equation}
larger for tighter components. Where the covariance itself is needed, it follows from inverting
\eqref{eq:components}:
\begin{equation}
  \bSigma_m =
  \begin{pmatrix}
    e^{-2a_m} + \eta_m^2 & -\eta_m e^{-c_m} \\
    -\eta_m e^{-c_m} & e^{-2c_m}
  \end{pmatrix},
  \qquad \eta_m = b_m\, e^{-a_m - c_m}.
  \label{eq:covariance}
\end{equation}

\section{Estimating the kernel width}
\label{app:kappa}

This appendix details how the per-keypoint constant $\kappa_k$ of the
kernel width \eqref{eq:bandwidth} is estimated during training, and how the
kernel is applied on non-square crops.

\paragraph{Measured errors.}
After every training step, the mode \eqref{eq:mode} is read out from that
step's predictions for every
annotated instance $i$ of keypoint $k$ in the batch, and its error relative to
the ground truth is divided by the object scale,
\begin{equation}
  \mathbf{e}_i = \frac{\hat{\x}_{\mathrm{mode},i} - \y_i}{s_i} = (e_{i,x}, e_{i,y}) .
\end{equation}
Errors are measured in pixels of the source image and divided by the square
root of the object's area, as in OKS, so that a given miss has the same size in
every direction, even on a non-square crop. The errors are thus those of the
weights being trained, on augmented training crops at every token budget.
Across the training data, they form a cloud around the
origin.

\paragraph{The quantity to estimate.}
The OKS kernel $\exp(-\lVert \mathbf{d} \rVert^2 / 2\beta^2)$ is, up to a
constant, the density of $\N(\mathbf{0}, \beta^2 \mathbf{I})$: its width is
a standard deviation along each axis, not a distance. To match that form,
$\kappa_k$ should be the per-axis spread of the error cloud. We model the
errors as $\mathbf{e}_i \sim \N(\mathbf{0}, \sigma^2 \mathbf{I})$, with
independent components of equal standard deviation $\sigma$ along $x$ and $y$,
and estimate $\sigma$.

\paragraph{From distances to $\sigma$.}
Only the lengths $z_i = \lVert \mathbf{e}_i \rVert$ enter the estimate, and a
typical length is larger than $\sigma$, since it combines the errors along both
axes. Under the model above, $\mathbb{E}[z^2] = \mathbb{E}[e_x^2] +
\mathbb{E}[e_y^2] = 2\sigma^2$, so the per-axis variance is half the mean
squared distance,
\begin{equation}
  \hat{\sigma}_k^2 = \frac{1}{2 n_k} \sum_{i=1}^{n_k} z_i^2 ,
\end{equation}
over the $n_k$ annotated instances of keypoint $k$, which is the maximum-likelihood
estimate of $\sigma^2$. No error is clipped or down-weighted, so occasional gross
misses, such as left--right swaps, widen the kernel as they would widen the
spread of the model's actual errors.

\paragraph{Averaging over training.}
The sums $\sum_i z_i^2$ and counts $n_k$ are pooled over the current training
epoch: they accumulate after every training step and are reset at the start of
each epoch, and after every step $\kappa_k^2$ is set to the estimate so far,
$\kappa_k^2 = \hat{\sigma}_k^2$. A keypoint with no annotated instance in the
epoch keeps its previous value. Each checkpoint stores the estimate over the
epoch it was saved in; at inference $\kappa_k$ is fixed,
and the kernel width varies with the object only through the scale $s$.

\paragraph{Smoothing in cell coordinates.}
The OKS kernel is isotropic in the geometry of the source image, while the
mixture lives in cell coordinates, whose units differ between the axes on a
non-square crop. Measuring distances in units of the square root of the crop
window's area, a displacement $(\Delta x, \Delta y)$ in cells has squared length
$\Delta x^2\, \tfrac{w}{h\, s_x^2} + \Delta y^2\, \tfrac{h}{w\, s_y^2}$, with
$s_x, s_y$ from \eqref{eq:scale}, so the kernel of width $\beta_k$
\eqref{eq:bandwidth} is a Gaussian with covariance $\beta_k^2 \mathbf{D}$ in
cell coordinates,
\begin{equation}
  \mathbf{D} = \operatorname{diag}\!\left( s_x^2\, \tfrac{h}{w},\; s_y^2\, \tfrac{w}{h} \right),
\end{equation}
which reduces to $s_x^2 \mathbf{I}$ for a square grid. Each component's
covariance is widened to $\bSigma'_m = \bSigma_m + \beta_k^2 \mathbf{D}$, and
its precision factor is recomputed in closed form. Writing
$\bSigma'_m = \begin{pmatrix} A & B \\ B & C \end{pmatrix}$ and
$\Delta = AC - B^2$,
\begin{equation}
  \begin{aligned}
  a'_m &= \tfrac{1}{2}\left(\log C - \log \Delta\right), \\
  b'_m &= -\frac{B}{\sqrt{C \Delta}}, \qquad
  c'_m = -\tfrac{1}{2}\log C ,
  \end{aligned}
  \label{eq:widened}
\end{equation}
which satisfies $\Lm'_m \Lm'^{\top}_m = \bSigma'^{-1}_m$ for
$\Lm'_m = \begin{pmatrix} e^{a'_m} & 0 \\ b'_m & e^{c'_m} \end{pmatrix}$.
The mode search runs unchanged on the widened factors; the weights and means
are unchanged.

\section{Expected similarity in closed form}
\label{app:expected-sim}

The expected similarity \eqref{eq:expected-sim} of keypoint $k$ at the readout
point is $E_k = 2\pi\beta_k^2\, p_{k,\beta}(\hat{\x}_k)$ by
\eqref{eq:expected-kernel} and \eqref{eq:smoothed}. Expanding each widened
component of $p_{k,\beta}$ gives
\begin{equation}
  \begin{aligned}
  E_k &= \sum_{m=1}^{N} w_m\,
  \det\!\left( \mathbf{I} + \frac{\bSigma_m}{\beta_k^2} \right)^{-1/2} \\
  &\quad \times \exp\!\left( -\tfrac{1}{2}\, \mathbf{d}_m^\top \bigl(\bSigma_m + \beta_k^2 \mathbf{I}\bigr)^{-1} \mathbf{d}_m \right), \\
  \mathbf{d}_m &= \hat{\x}_k - \bmu_m ,
  \end{aligned}
  \label{eq:expected-sim-closed}
\end{equation}
with $\beta_k^2 \mathbf{D}$ in place of $\beta_k^2 \mathbf{I}$ in cell
coordinates (\cref{app:kappa}). For a single isotropic component,
$\bSigma_m = \sigma^2 \mathbf{I}$, it reduces to
$\tfrac{\beta_k^2}{\sigma^2 + \beta_k^2} \exp\bigl( -\lVert \mathbf{d}_m \rVert^2 / 2(\sigma^2 + \beta_k^2) \bigr)$,
the expected OKS derived by \citet{gu2024calibration}. Both factors of a term are at most $1$, so
each term is at most $w_m$ and $0 < E_k \le 1$. The two factors are the two
ways a prediction can be uncertain:
\begin{itemize}
  \item the \emph{spread} factor
  $\det(\mathbf{I} + \bSigma_m / \beta_k^2)^{-1/2}$ is close to $1$ when the
  component is much tighter than the kernel and small when it is much wider,
  so a vague prediction scores low even at its own peak;
  \item the \emph{distance} factor discounts components whose means lie far
  from the readout point, so probability mass that disagrees with the chosen
  location lowers the score.
\end{itemize}
\section{On metric mismatches}
\label{sec:metric-mismatches}

We report several AP scores that differ from the author-reported scores.

CIGPose~\cite{li2026cigpose} does not clearly identify which boxes it uses to compute AP in its COCO table.
We find that when we evaluate the author implementation
of the model on ground-truth boxes, we reproduce their reported scores.
In our det56 table, we report our measurement of their model on det56 detections.
Relatedly, ProbPose~\cite{purkrabek2025probpose} reports its AP with ground-truth boxes,
whereas our main comparison uses det56 detections, so we use their implementation and recompute their score using det56 boxes.
\Cref{tab:gt-reproductions} gives our measurements of both models using ground-truth boxes and det56 detections,
as well as the scores their authors report.

For YOLO26~\cite{jocher2026yolo26}, we find that when we evaluate on the subset of COCO val that contains people,
we reproduce the reported scores of YOLO26-S, -L and -X to within 0.1 AP,
while our scores for YOLO26-M and YOLO26-N are 0.2 and 0.3 AP lower.
In this paper, we standardize on using the entire COCO validation set, as for every other model,
and there YOLO26 scores 0.1 to 0.9 AP below its reported numbers (\cref{tab:exp-f1}).

YOLO26's validation code also does not run the network on a $640\times640$ input.
It resizes each image so that its long side is 640 pixels and then pads that side to 672 pixels~\cite{ultralyticsval},
so its reported accuracy is that of an input whose long side is 672 pixels.
We compile each one-stage model at a single input size,
so to keep accuracy and latency on the same artifact we evaluate and time YOLO26 on a $672\times672$ input that holds the resized image inside a 16-pixel border.
That input has about 10\% more pixels than $640\times640$, and the GFLOPs in \cref{tab:exp-f1} are higher than those of the $640\times640$ network by the same 10\%.

\begin{table}[!htbp]
\centering
\caption{COCO body AP of the released CIGPose and ProbPose models.
Our rows are measured with the authors' implementations, on det56 detections and on ground-truth (GT) boxes.
Reported rows are the authors' own scores~\cite{li2026cigpose,purkrabek2025probpose}.
CIGPose reports flip-tested AP, and ProbPose does not state its flip setting.}
\label{tab:gt-reproductions}

\footnotesize
\fitcolumn{\begin{tabular}{@{}lclrr@{}}
\toprule
Model & Resolution & Result & No-flip AP & Flip AP \\
\midrule
CIGPose-M & $256\times192$ & Ours, det56 & 73.5 & 74.5 \\
CIGPose-M & $256\times192$ & Ours, GT & 75.5 & 76.6 \\
CIGPose-M & $256\times192$ & Reported & -- & 76.6 \\
\addlinespace[3pt]
CIGPose-L & $256\times192$ & Ours, det56 & 74.7 & 75.3 \\
CIGPose-L & $256\times192$ & Ours, GT & 76.7 & 77.6 \\
CIGPose-L & $256\times192$ & Reported & -- & 77.6 \\
\addlinespace[3pt]
CIGPose-L & $384\times288$ & Ours, det56 & 75.6 & 76.1 \\
CIGPose-L & $384\times288$ & Ours, GT & 77.5 & 78.6 \\
CIGPose-L & $384\times288$ & Reported & -- & 78.5 \\
\addlinespace[3pt]
ProbPose-S & $256\times192$ & Ours, det56 & 74.4 & 75.1 \\
ProbPose-S & $256\times192$ & Ours, GT & 75.5 & 76.6 \\
ProbPose-S & $256\times192$ & Reported & -- & 76.6 \\
\bottomrule
\end{tabular}}
\end{table}
\begin{table}[!htbp]
\centering
\caption{Abbreviations for extra pose data in the comparison tables.
Pose-pretrained initialization and teacher supervision are included,
while generic visual and detection pretraining are excluded.
"No" denotes no extra pose data in the documented training recipe, and "--" denotes unresolved pose-training ancestry.}
\label{tab:pose-data-key}
\footnotesize
\begin{tabular}{@{}lp{0.72\linewidth}@{}}
\toprule
Label & Dataset or mixture \\
\midrule
COCO & COCO body keypoints~\cite{lin2014coco}. Listed in the COCO-WholeBody tables for every model that starts from weights trained on them;
Body7 and Cocktail14 already contain them. On COCO itself they are the benchmark's own training data and are not listed. \\
AIC & AI Challenger. \\
CP & CrowdPose. \\
V6 & Shorthand here for the released ViTPose++ and PoseBH six-dataset mixture:
COCO, AIC, MPII, AP-10K, APT-36K and COCO-WholeBody~\cite{xu2022vitposepp,jeong2025posebh}. \\
Body7 & COCO, AIC, MPII, CrowdPose, sub-JHMDB, Halpe and
PoseTrack18~\cite{lu2024rtmo,rtmposerelease}. \\
Body7+UBody & Body7 plus UBody; DWPose-L includes Body7 through
its teacher~\cite{yang2023dwpose,dwposerelease}. \\
Cocktail14 & COCO-WholeBody, AIC, MPII, CrowdPose, sub-JHMDB, Halpe,
PoseTrack18, UBody, Human-Art, WFLW, 300W, COFW, LaPa and
InterHand2.6M~\cite{jiang2024rtmw}. \\
\bottomrule
\end{tabular}
\end{table}
\section{Qualitative uncertainty}
\label{sec:qualitative-appendix}

\begin{figure}[!htbp]
  \centering
  \includegraphics[width=\linewidth]{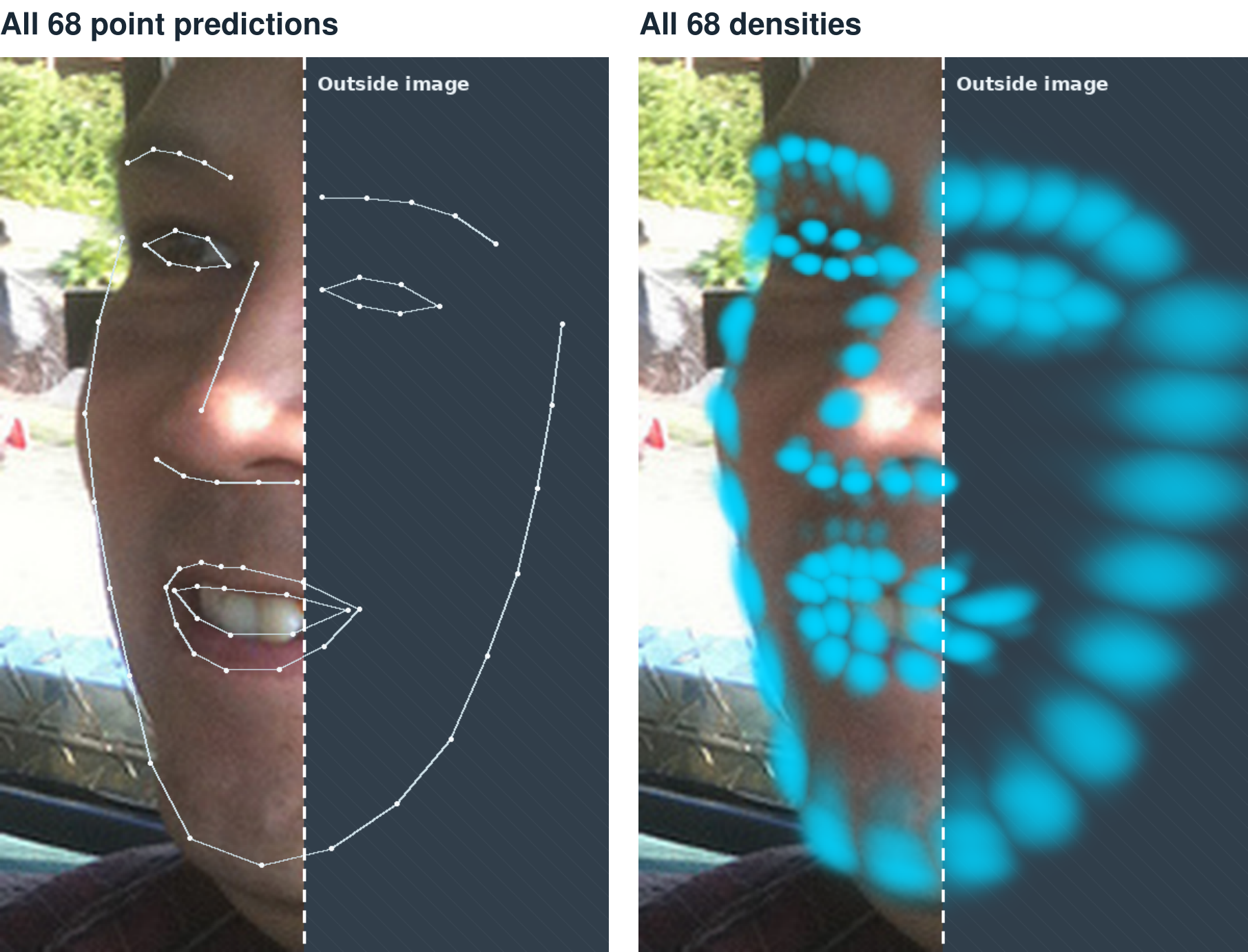}
  \caption{\textbf{Predictions beyond the image boundary.}
  \modelname can predict keypoint locations beyond the edge of the image. Here,
  we see that the model makes feasible predictions about the locations
  of facial keypoints, while displaying increased uncertainty
  about those locations as we move further away from the image.}
  \label{fig:qualitative-truncation}

  \vspace{12pt}
  \includegraphics[width=\linewidth]{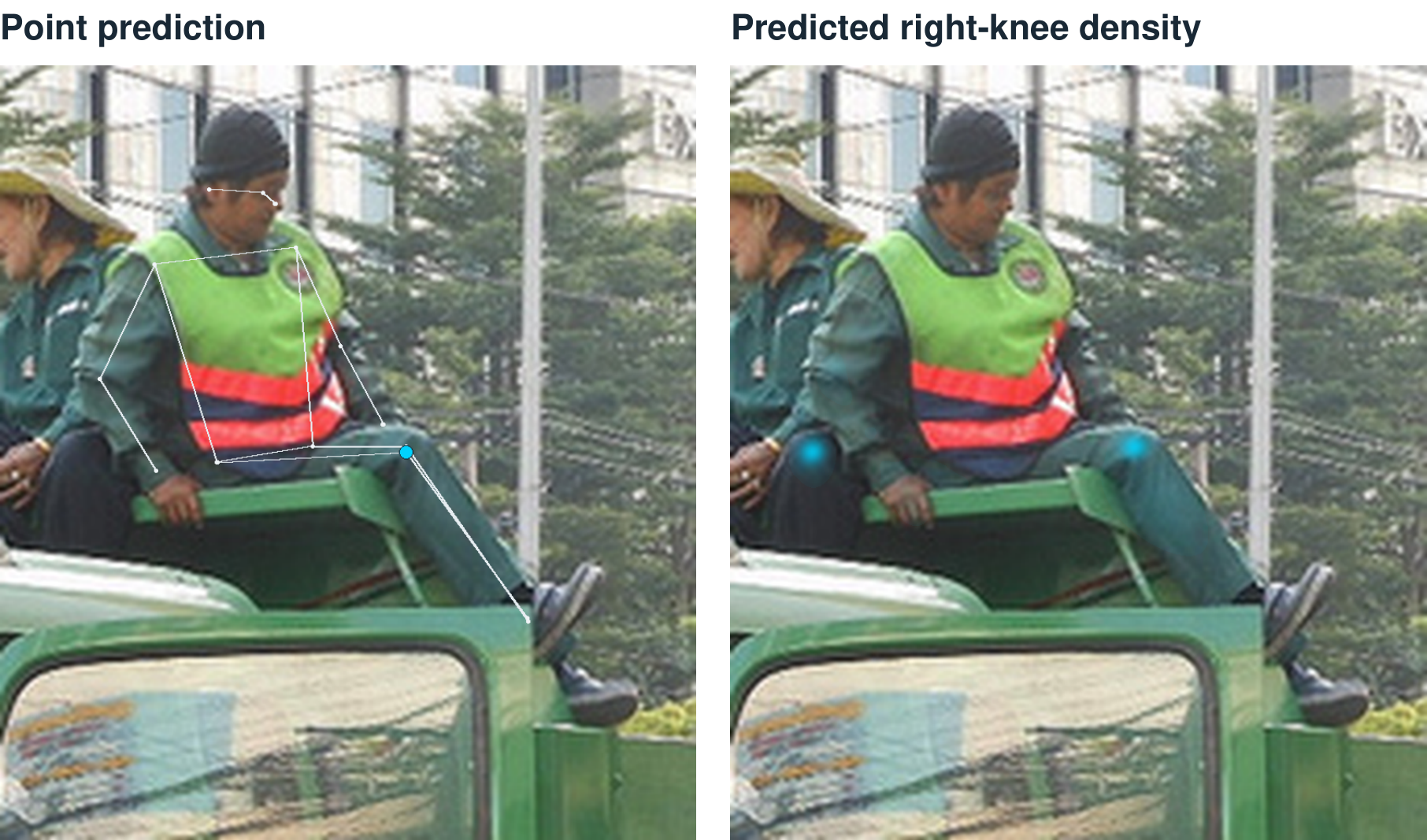}
  \caption{\textbf{One knee, two hypotheses.}
  \modelname can directly represent multimodal uncertainty. Here, there are two
  possible orientations for the man sitting on the roof, so the model represents
  both via two separate hypotheses as to the location of his knee.
  Ultimately, the uncertainty decodes to the correct knee location.}
  \label{fig:qualitative-rooftop-knee}
\end{figure}

\begin{figure*}[!tb]
  \centering
  \includegraphics[width=0.95\textwidth]{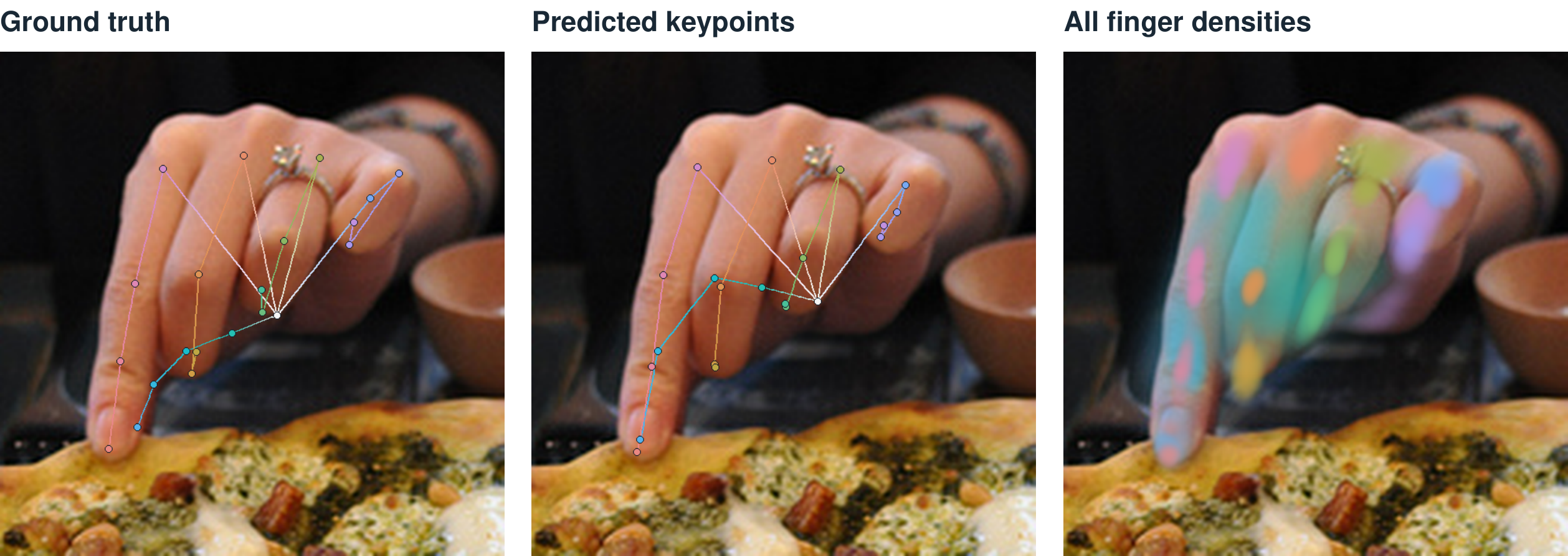}

  \vspace{10pt}
  \includegraphics[width=0.95\textwidth]{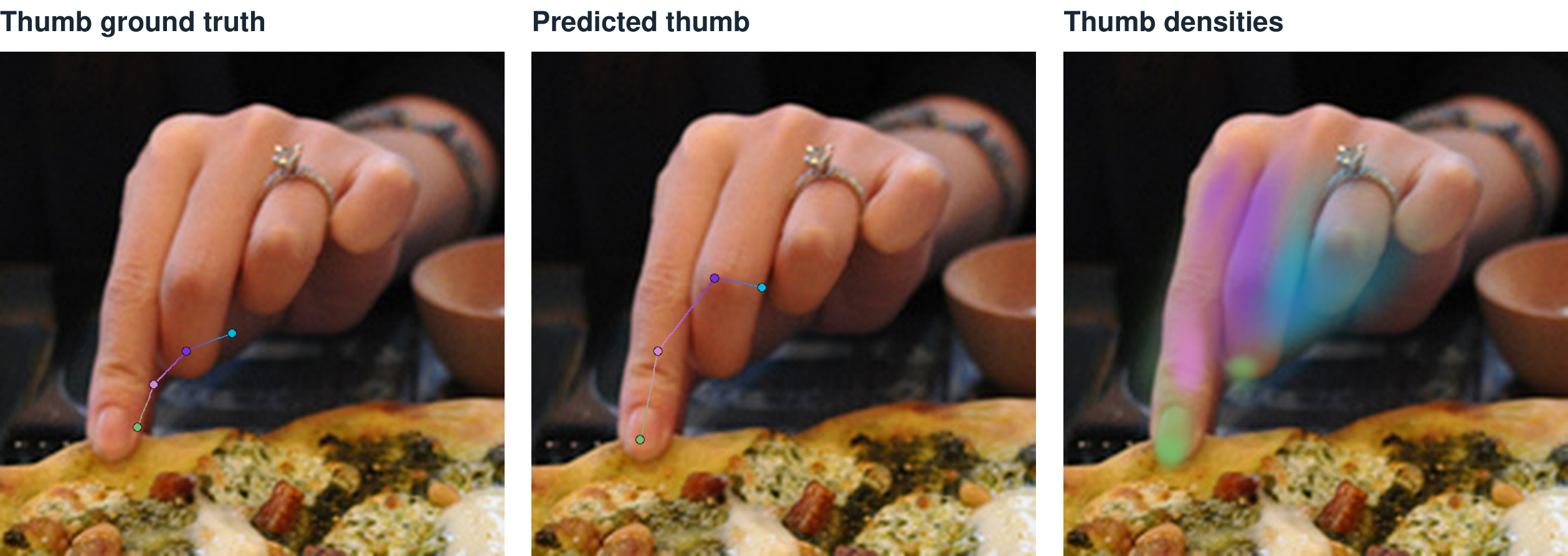}
  \caption{\textbf{Articulated fingers and occlusion.}
  \modelname can model uncertainty under occlusion in fine-grained points such as finger joints.
  Here, the model is uncertain as to the location of the thumb, and represents a diffuse
  range of possibilities. Ultimately, upon decoding it decides that probably the thumb
  is helping to grip the pizza, which agrees with the ground truth.}
  \label{fig:qualitative-articulated-hand}
\end{figure*}

\begin{figure}[!tb]
  \centering
  \resizebox{\linewidth}{!}{%
  \begin{tikzpicture}
    \node[anchor=south west, inner sep=0] (cmp) {\includegraphics[width=453pt]{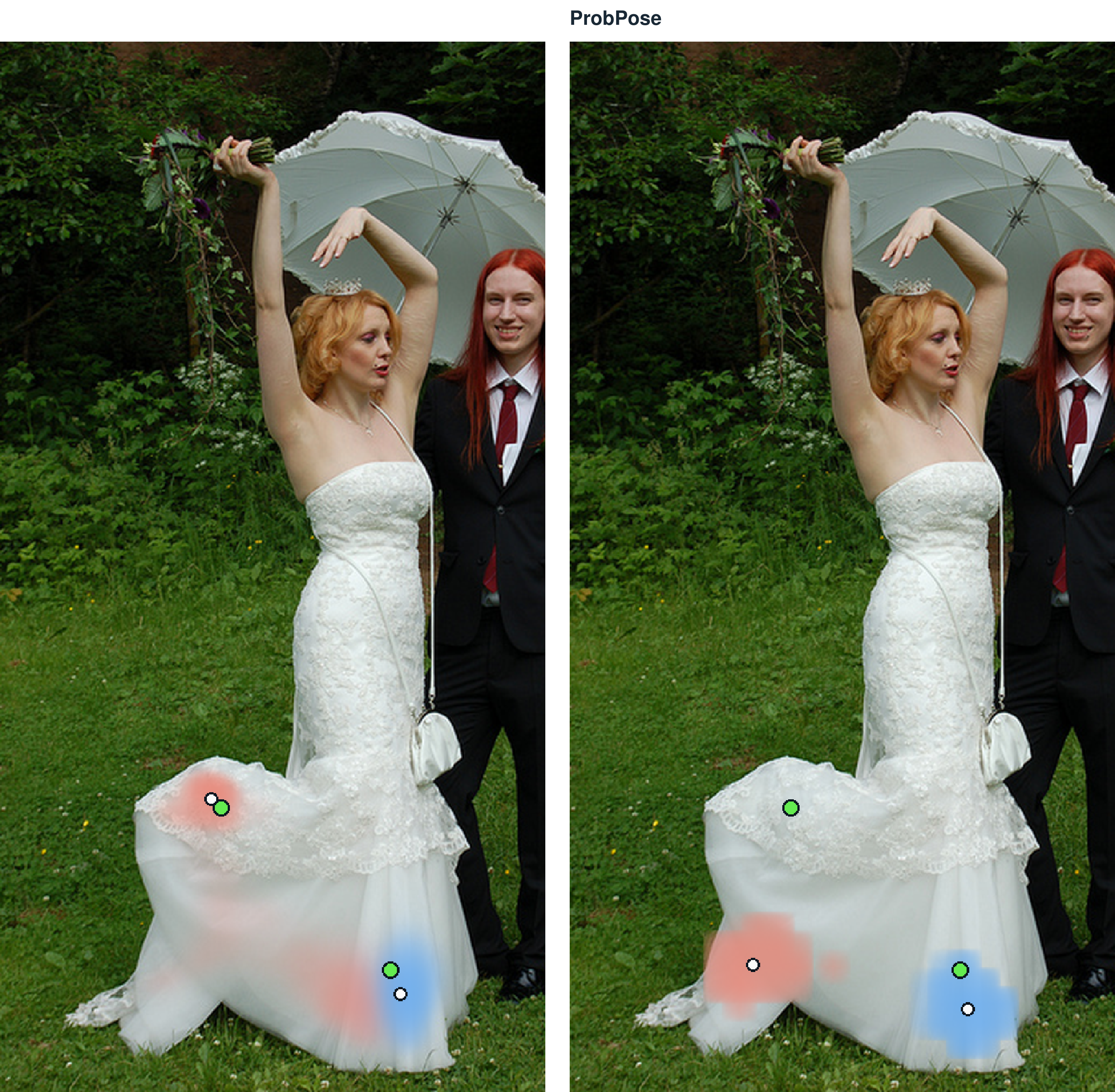}};
    \begin{scope}[x={(cmp.south east)}, y={(cmp.north west)}]
      \node[anchor=base west, inner sep=0, font={\fontsize{8.06}{9}\selectfont\sffamily\bfseries}, text={rgb,255:red,25;green,41;blue,54}] at (0, 0.9772) {\modelname};
    \end{scope}
  \end{tikzpicture}}
  \caption{\textbf{Comparison between \modelname and ProbPose.}
  \modelname and ProbPose both predict spatial uncertainties.
  Here, we see that the uncertainty of ProbPose is blocky, while \modelname is continuous.
  We also observe that the correct location for the ambiguous ankle is not in the uncertainty region of ProbPose,
  while \modelname well-expresses the ambiguity. Both models share a similar uncertainty around
  the less ambiguous ankle. White markers indicate predictions and green markers indicate ground-truth annotations.}
  \label{fig:qualitative-probpose-dress}
\end{figure}

We share additional nontrivial examples of uncertainty for \modelname.
\Cref{fig:qualitative-truncation} shows predictions beyond the image boundary,
\cref{fig:qualitative-rooftop-knee} a knee with two hypotheses,
and \cref{fig:qualitative-articulated-hand} articulated fingers under occlusion.
\Cref{fig:qualitative-probpose-dress} compares \modelname with ProbPose on the image of \cref{fig:qualitative-dress}.

\section{Uncertainty calibration}
\label{sec:uncertainty-calibration}

\modelname's densities assign probabilities to possible keypoint locations.
For these probabilities to express reliable confidence, their stated coverage
should agree with observed frequencies: a region containing 95\% of the
predicted probability mass should contain the annotated keypoint in about
95\% of cases. We test this correspondence directly.

The model predicts both presence and location conditional on presence.
For keypoint $k$, let $\lambda_k$ be its predicted presence probability and
$p_k$ its conditional GMM density. The absent state carries no spatial
localization, so we represent it by a uniform density over the padded input
crop $C$, assigning equal probability per unit area. Marginalizing over presence
then gives the spatial distribution whose coverage we evaluate:
\begin{equation}
  q_k(\x) = \lambda_k p_k(\x)
    + (1-\lambda_k)\frac{\mathbf{1}_{C}(\x)}{|C|}.
  \label{eq:calibration-background}
\end{equation}
We use the original mixture and presence predictions directly, with no fitted
calibration parameters or additional smoothing.

We evaluate \emph{highest-density regions} using the density-quantile approach
of \citet[Sec.~3.2]{hyndman1996hdr}. Intuitively, lower a contour from the
density peaks until it encloses the desired probability mass. A 20\% region
contains 20\% of the predicted probability, concentrated at the most likely
locations. Multiple hypotheses can produce separate regions around different
peaks; increasing the percentage expands these regions.

We measure coverage on in-crop keypoints in COCO val2017~\cite{lin2014coco}
with \modelname-L at 576 tokens, using ground-truth boxes and no flip testing.
Both visible and occluded keypoints are included.
\Cref{tab:uncertainty-calibration} shows close agreement between nominal and
observed coverage: for example, the predicted 20\% regions contain 20.8\% of
annotations. Averaged over these keypoints, each region contains the annotation
about as often as its probability mass says it should. The largest gap is 1.0
percentage points, for the 80\% regions (79.0\%), and the mean gap across
levels is 0.6.

\begin{table}[!htbp]
  \centering
  \caption{Nominal and observed coverage for in-crop COCO keypoints using
  \cref{eq:calibration-background}. Observed coverage is close to the regions'
  nominal probability mass.}
  \label{tab:uncertainty-calibration}
  \begin{tabular}{rr}
    \toprule
    Nominal coverage (\%) & Observed coverage (\%) \\
    \midrule
    10 & 10.9 \\
    20 & 20.8 \\
    30 & 30.7 \\
    40 & 40.5 \\
    50 & 50.2 \\
    60 & 59.7 \\
    70 & 69.2 \\
    80 & 79.0 \\
    90 & 89.0 \\
    95 & 94.5 \\
    99 & 99.0 \\
    \bottomrule
  \end{tabular}
\end{table}
\section{Analysis of heatmap bandwidth in ViTPose}
\label{sec:heatmap-target-bandwidth}
\begingroup
\setlength{\intextsep}{6pt}
\setlength{\textfloatsep}{6pt}

\paragraph{Setup.}
To test bandwidth sensitivity in MSE-based heatmap training, we train ten
ViTPose-S models~\cite{xu2022vitpose} with the same MAE-pretrained backbone,
$256\times192$ input, augmentations, and seed. Only the Gaussian target standard deviation
$\sigma\in\{0.5,1.0,\ldots,5.0\}$ changes, in heatmap-grid pixels.

\begin{figure}[!tb]
  \centering
  \includegraphics[width=\linewidth,trim=0 0 235 0,clip]{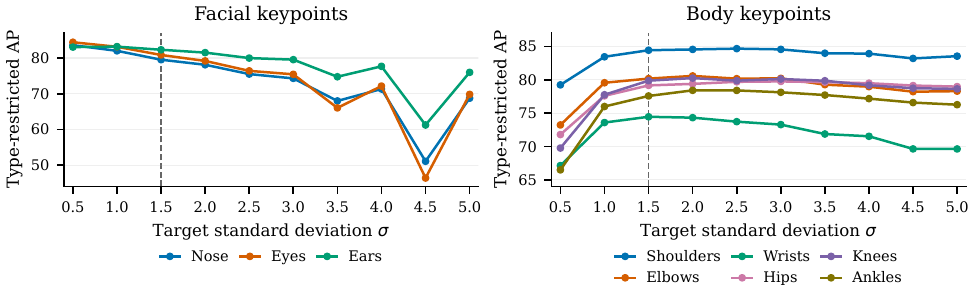}\\[2pt]
  \includegraphics[width=\linewidth,trim=233 0 0 0,clip]{figures/ablations/vitpose-target-bandwidth.pdf}
  \caption{AP response to training-target bandwidth. Each model uses one shared
  $\sigma$ for all joints. The dashed line marks the overall-best setting,
  $\sigma=1.5$. Note the different vertical ranges.}
  \label{fig:vitpose-target-bandwidth}
\end{figure}

\paragraph{Results.}
The best overall AP is 76.0 at $\sigma=1.5$, but no single tested bandwidth
maximizes AP for every keypoint type
(\Cref{fig:vitpose-target-bandwidth,tab:vitpose-target-bandwidth}).
Nose and eye AP peak at $\sigma=0.5$, improving by 4.1 and 3.5 points over
the overall-best setting. Shoulders and hips peak at 2.5 and 3.0, respectively,
with flatter responses. The fluctuations in AP at higher bandwidths for the facial keypoints
may be due to training instability with that amount of blurring for such small keypoints.

\paragraph{Comparison with GMM.}
We also train the same ViTPose-S backbone, under the same recipe, with \modelname's mixture in place of the heatmap.
Its head, likelihood loss, smoothed-mode readout and density score replace ViTPose's heatmap head, MSE loss, DARK readout
and standard heatmap score.
This one model, with no bandwidth to choose, reaches 77.6 AP on the full pose, against 76.0 for the best single bandwidth.
From \Cref{tab:vitpose-target-bandwidth} we see that the single mixture model does about as well as picking the best bandwidth for each keypoint type.

\begin{table*}[!tb]
  \centering
  \footnotesize
  \setlength{\tabcolsep}{3.6pt}
  \caption{Per-type AP with ground-truth boxes and flip testing. Bold marks
  each row's maximum before rounding. Compare results within each row, rather
  than absolute AP across keypoint subsets. The MSE columns use separate models
  trained at each target bandwidth. The GMM column trains a single model with no tuned bandwidth.}
  \label{tab:vitpose-target-bandwidth}
  \begin{tabular}{@{}l*{10}{r}|r@{}}
    \toprule
    Type / $\sigma$ & 0.5 & 1.0 & 1.5 & 2.0 & 2.5 & 3.0 & 3.5 & 4.0 & 4.5 & 5.0 & GMM \\
    \midrule
    Nose & \textbf{83.6} & 82.0 & 79.5 & 78.1 & 75.5 & 74.3 & 68.0 & 71.3 & 51.1 & 68.7 & 83.5 \\
    Eyes & 84.4 & 83.1 & 80.9 & 79.2 & 76.4 & 75.4 & 66.0 & 72.1 & 46.4 & 69.8 & \textbf{84.6} \\
    Ears & 83.1 & 83.2 & 82.3 & 81.5 & 80.0 & 79.5 & 74.8 & 77.7 & 61.2 & 76.0 & \textbf{83.7} \\
    Shoulders & 79.2 & 83.4 & 84.4 & 84.5 & 84.7 & 84.6 & 84.0 & 83.9 & 83.2 & 83.5 & \textbf{84.9} \\
    Elbows & 73.2 & 79.6 & 80.2 & 80.6 & 80.2 & 80.2 & 79.3 & 79.0 & 78.2 & 78.3 & \textbf{81.1} \\
    Wrists & 67.1 & 73.6 & 74.5 & 74.3 & 73.7 & 73.3 & 71.9 & 71.5 & 69.6 & 69.6 & \textbf{75.3} \\
    Hips & 71.8 & 77.6 & 79.2 & 79.4 & 79.7 & 79.8 & 79.6 & 79.5 & 79.1 & 79.0 & \textbf{79.9} \\
    Knees & 69.8 & 77.8 & 79.9 & \textbf{80.3} & 79.9 & 80.1 & 79.9 & 79.2 & 78.7 & 78.6 & 80.1 \\
    Ankles & 66.5 & 76.0 & 77.6 & \textbf{78.4} & 78.4 & 78.1 & 77.7 & 77.2 & 76.6 & 76.3 & 78.1 \\
    \midrule
    Full pose & 69.3 & 74.7 & 76.0 & 76.0 & 75.4 & 75.0 & 72.7 & 73.4 & 68.1 & 72.2 & \textbf{77.6} \\
    \bottomrule
  \end{tabular}
\end{table*}

\paragraph{Implications for transfer.}
The globally selected width is a compromise even within COCO. These results
suggest that new keypoints or annotation-error distributions can require
retuning an MSE-based method's target width. \modelname avoids prescribed heatmap target widths during density
training and estimates readout widths from observed localization errors,
which avoids this tuning step. This may make transferring to new datasets easier.
\endgroup
\section{Resolution and WholeBody keypoint accuracy}
\label{app:wholebody-resolution}
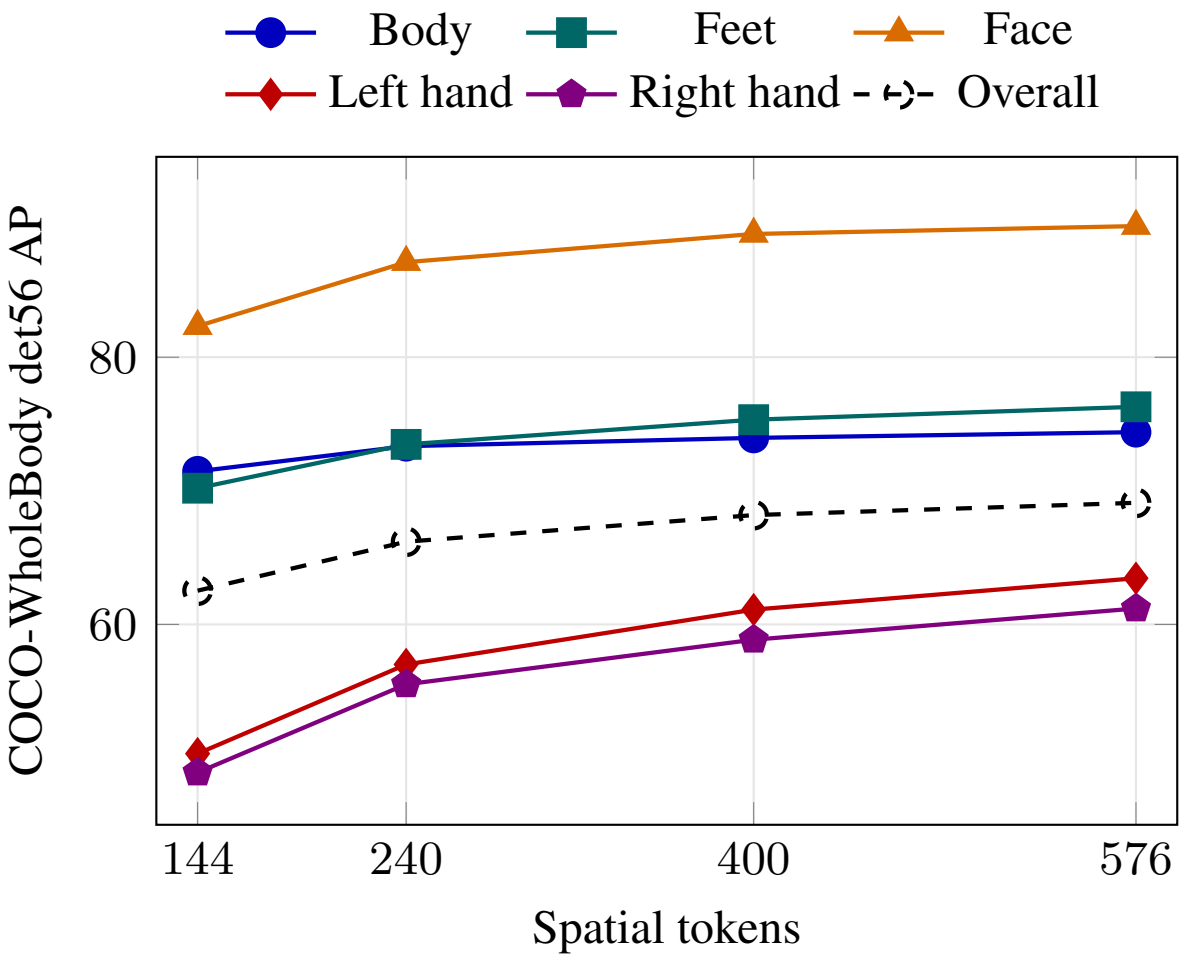
\begin{figure}[!tb]
\centering
\begin{tikzpicture}
\begin{axis}[
 width=\linewidth,height=6cm,
 xlabel={Spatial tokens},ylabel={COCO-WholeBody det56 AP},
 xmin=125,xmax=595,xtick={144,240,400,576},ymin=45,ymax=95,
 grid=major,grid style={gray!20},
 legend style={at={(0.5,1.03)},anchor=south,legend columns=3,draw=none,font=\small},
 tick label style={font=\small},label style={font=\small},
 every axis plot/.append style={thick,mark size=2.5pt}]
\addplot[color=blue!75!black,mark=*] table[x=tokens,y=body,col sep=comma]{data/wholebody-s-resolution.csv};\addlegendentry{Body}
\addplot[color=teal!80!black,mark=square*] table[x=tokens,y=feet,col sep=comma]{data/wholebody-s-resolution.csv};\addlegendentry{Feet}
\addplot[color=orange!85!black,mark=triangle*] table[x=tokens,y=face,col sep=comma]{data/wholebody-s-resolution.csv};\addlegendentry{Face}
\addplot[color=red!75!black,mark=diamond*] table[x=tokens,y=left_hand,col sep=comma]{data/wholebody-s-resolution.csv};\addlegendentry{Left hand}
\addplot[color=violet,mark=pentagon*] table[x=tokens,y=right_hand,col sep=comma]{data/wholebody-s-resolution.csv};\addlegendentry{Right hand}
\addplot[color=black,dashed,mark=o] table[x=tokens,y=overall,col sep=comma]{data/wholebody-s-resolution.csv};\addlegendentry{Overall}
\end{axis}
\end{tikzpicture}
\caption{Effect of resolution on \modelname-S WholeBody accuracy.}
\label{fig:wholebody-resolution}
\end{figure}

We vary the inference token budget of a single \modelname-S WholeBody checkpoint while keeping its learned weights and saved kernel widths fixed.
Figure~\ref{fig:wholebody-resolution} reports det56 AP for each anatomical region.
Increasing the budget from 240 to 576 tokens raises body AP by 1.1 points, compared with 6.5 and 5.7 points for the left and right hands.
Face AP improves by 2.7 points and feet AP by 2.8 points.
The benefit of additional resolution is largest for the hands in this setting.

\Cref{tab:exp-parts} gives det56 AP by anatomical region for each \modelname model.

\begin{table}[!htbp]
\centering
\caption{COCO-WholeBody det56 AP by anatomical region without flip testing.
Bold marks the best reported value in each column.}
\label{tab:exp-parts}
\small
\fitcolumn{\begin{tabular}{@{}lccrrrrrr@{}}
\toprule
Model & Resolution & \shortstack{Extra pose\\data} & Overall & Body & Feet & Face & \shortstack{Left\\hand} & \shortstack{Right\\hand} \\
\midrule
\modelname-N & 240~tok. & COCO & 61.0 & 68.9 & 65.3 & 84.1 & 49.6 & 48.9 \\
\modelname-S & 240~tok. & COCO & 66.2 & 73.4 & 73.7 & 87.0 & 57.0 & 55.3 \\
\modelname-M & 240~tok. & COCO & 69.1 & 75.4 & 78.5 & 88.2 & 61.3 & 59.0 \\
\modelname-L & 240~tok. & COCO & 72.0 & 78.3 & 81.5 & 88.8 & 65.7 & 63.7 \\
\modelname-L & 576~tok. & COCO & \textbf{73.6} & \textbf{78.6} & \textbf{82.5} & \textbf{90.7} & \textbf{69.2} & \textbf{66.5} \\
\bottomrule
\end{tabular}}
\end{table}

\end{document}